\documentclass{article}
\usepackage{arxiv}
\usepackage[T1]{fontenc}
\usepackage{amsmath,amssymb,amsthm,bm}
\usepackage{booktabs,array,multirow,tabularx}
\usepackage[round,authoryear]{natbib}
\usepackage{graphicx}
\usepackage{xcolor}
\usepackage{tikz}
\usetikzlibrary{arrows.meta,positioning,calc,fit}
\usepackage{enumitem}
\usepackage[ruled,vlined,linesnumbered]{algorithm2e}
\usepackage[colorlinks=true,linkcolor=blue!50!black,citecolor=blue!50!black,urlcolor=blue!50!black]{hyperref}
\usepackage{cleveref}
\usepackage{placeins}
\crefname{equation}{Eq.}{Eqs.}
\crefname{figure}{Fig.}{Figs.}
\crefname{table}{Table}{Tables}
\crefname{section}{Section}{Sections}
\crefname{algocf}{Algorithm}{Algorithms}
\AtBeginDocument{\crefname{algorithm}{Algorithm}{Algorithms}\crefname{proposition}{Proposition}{Propositions}\crefname{definition}{Definition}{Definitions}}

\newtheorem{proposition}{Proposition}[section]
\newtheorem{definition}{Definition}[section]
\theoremstyle{remark}
\newtheorem{remark}{Remark}[section]
\newcommand{\R}{\mathbb{R}}
\newcommand{\C}{\mathbb{C}}
\newcommand{\F}{\mathcal{F}}
\newcommand{\K}{\mathcal{K}}
\newcommand{\Nb}{\mathcal{N}}
\newif\ifnomenclature
\nomenclaturefalse

\begin{document}
\title{A two-level graph-kernel Fourier neural operator for multiscale operator learning}

\author{
  Yeyu Zhang\\
  School of Mathematics\\
  Shanghai University of Finance and Economics\\
  No.~777 Guoding Road, Shanghai 200433, China\\
  \texttt{zhangyeyu@mail.shufe.edu.cn}\\
  \And
  Changhong Mou\thanks{Corresponding author.}\\
  Department of Mathematics and Statistics\\
  Utah State University, Logan, UT 84322, USA\\
  \texttt{changhong.mou@usu.edu}}

\date{December 24, 2026}
\maketitle

\begin{abstract}
The Fourier neural operator learns solution operators of partial differential equations with a global convolution
that keeps only the lowest Fourier modes and is the same at every point. Both properties limit its
accuracy on multiscale problems, such as flow through heterogeneous media. We propose a two-level
graph-kernel Fourier neural operator, whose two levels act side by side in every layer. The coarse level is the
unchanged Fourier block. The fine level is a local graph kernel, whose learned stencil weights are rescaled by factors computed from the hidden field at the two ends
of each edge. It is evaluated exactly by a few convolutions, at a cost linear in the number of grid points. The model
contains the Fourier neural operator, with and without a fixed local convolution, as special cases.
We train it separately for each resolution on Darcy flow, with several types of coefficient, and on the Navier--Stokes
equations. Its mean error is lower than that of the Fourier neural operator in every case, and than that of the
model with a fixed local convolution in all cases but one, although some of these differences are
within the variation between training runs. On the Darcy benchmark, a control model with the same number of parameters
but a static kernel recovers only a small part of the gain from solution dependence. For a continuous coefficient without interfaces, a
fixed local convolution makes the Fourier neural operator less accurate, whereas the proposed model improves it.
\end{abstract}


\ifnomenclature
\section*{Nomenclature}
\begin{tabular}{@{}p{0.14\textwidth}p{0.80\textwidth}@{}}
$a$ & input function of the PDE (coefficient or initial condition)\\
$\bar a(x,y)$ & mean of $a(x)$ and $a(y)$ in the finite-volume scheme\\
$\mathcal A,\,\mathcal U$ & function spaces of the inputs and of the solutions\\
$A_\pi,\,A_\rho$ & learned matrices of the receiver and sender weights\\
$b$ & learned bias of a layer\\
$C$ & number of channels of the hidden field\\
$c_\pi,\,c_\rho$ & learned offsets of the receiver and sender weights\\
$C_w$ & convolution with the stencil $w$\\
$D$ & spatial domain\\
$d$ & number of space dimensions\\
$\mathcal F$ & discrete Fourier transform\\
$f$ & forcing term of the Navier--Stokes equations; scalar field in $M_f$\\
$\mathcal G_\tau$ & Gaussian random field with inverse length scale $\tau$\\
$h$ & mesh size\\
$\mathcal K_F$ & Fourier kernel integral operator (coarse level)\\
$K_G[v]$ & solution-dependent graph kernel operator (fine level)\\
$L$ & number of layers\\
$\mathcal L$ & loss function\\
$\mathcal M$, $M$ & set of retained wavenumbers; number of retained modes per dimension\\
$M_f$ & multiplication operator, $(M_fu)(x)=f(x)u(x)$\\
$N$ & number of grid points\\
$\mathcal N_r(x)$ & neighbourhood of radius $r$ of the grid point $x$\\
$N_{\rm tr}$ & number of training pairs\\
$\mathcal N_\theta$ & parametric approximation of the solution operator\\
$P$ & number of materials (phases) of a medium\\
$P_{\rm in},\,P_{\rm out}$ & lifting and projection maps\\
$Q$ & number of terms of the graph kernel\\
$R_k$ & learned Fourier multiplier at wavenumber $k$\\
$r$ & radius of the neighbourhood, in grid cells\\
$\mathcal S$ & solution operator\\
$s$ & number of grid points per space dimension\\
$t$ & time\\
$u,\,\hat u$ & solution; prediction of the model\\
$\mathbf u$ & velocity\\
$v$ & hidden field\\
$W$ & learned pointwise matrix of a layer\\
$W^q_\delta$ & learned stencil of term $q$ at offset $\delta$\\
$x,\,y$ & points of the domain (grid points)\\[4pt]
\multicolumn{2}{@{}l}{\textbf{Greek symbols}}\\
$\delta$ & offset between two grid points, in grid cells\\
$\theta$ & parameters of the model\\
$\kappa$ & kernel of a kernel integral operator\\
$\mu$ & probability measure of the inputs\\
$\nu$ & viscosity\\
$\pi_q$ & receiver weight of term $q$\\
$\rho_q$ & sender weight of term $q$\\
$\sigma$ & activation function\\
$\Phi$ & general kernel that depends on the hidden field at both ends of an edge\\
$\omega,\,\omega_0$ & vorticity; initial vorticity\\
\end{tabular}
\fi

\section{Introduction}\label{sec:intro}

Uncertainty quantification, inverse problems, design and data
assimilation~\citep{bao2020levy,popov2021mfenkf} require the solution of
the same partial differential equation (PDE) for many coefficients, forcing terms or initial conditions. For
multiscale problems each solve is expensive, because the fine scales must be resolved, and a classical solver repeats
this cost for every query. This has motivated data-driven surrogates, which are trained once and then evaluated
cheaply. Examples are learned evolution operators and samplers for unknown and
stochastic systems~\citep{chen2022nodal,chen2024sfml,yang2024prnf}, coarse-grained and multi-fidelity
models~\citep{bakarji2021coarse,song2022transfer,guo2022multifidelity}, deep multiscale model reduction for heterogeneous
media~\citep{wang2020reduced,wang2020dmml,vasilyeva2020learning}, data-driven reduced-order
models and their closures~\citep{gruber2022comparison,maulik2021advection,ahmed2021closures}, and neural-network
turbulence closures~\citep{grogan2025closures}. Neural operators~\citep{lu2021deeponet,li2020gno,kovachki2023} learn the map from
the input functions of a PDE to its solution, so that one evaluation of the network gives the solution for a new input.

The Fourier neural operator (FNO)~\citep{li2021fno} is one of the most widely used neural operators. Each of its layers
applies a convolution in Fourier space and keeps only the lowest Fourier modes. Every output point then depends on
every input point, at the cost of a fast Fourier transform. The FNO has been applied to weather
forecasting~\citep{pathak2022fourcastnet}, geological storage of carbon dioxide and multiphase
flow~\citep{wen2022ufno,wen2023nested}, seismic wave propagation and inversion~\citep{yang2021seismic}, large-eddy
simulation of turbulence~\citep{li2022les}, the mechanical response of heterogeneous materials~\citep{you2022ifno},
plasma dynamics~\citep{gopakumar2024plasma}, and standing waves~\citep{mou2026standing}. It has also been extended to
general geometries~\citep{li2023geofno,li2023gino} and combined with the governing equations during
training~\citep{li2024pino}. Related developments in scientific machine learning include physics-informed networks and
operators~\citep{mou2025pasnet,lu2026ipinner,lu2026morephynet,zhong2024label}, uncertainty quantification for operator
networks~\citep{moya2023griduq}, operator networks that correct reduced-order models~\citep{demo2023deeponet}, neural
representations of reduced bases~\citep{mou2026neuralpod}, and training with inexpensive physics-based
data~\citep{zhang2026cheap}; see~\citet{kovachki2023,kovachki2024} for reviews.

Two properties of the Fourier convolution limit the FNO on multiscale problems, such as flow through media with sharp
material interfaces. The first is \emph{spectral truncation}. The convolution neither uses nor produces content above
the retained modes, so finer structure must come from the pointwise parts of the network. The tendency of neural
networks to learn coarse scales first~\citep{rahaman2019,xu2019} adds to this difficulty, and high-frequency errors of
the FNO on multiscale PDEs are documented in~\citet{liu2024hano}. For physics-informed networks, scale information has
been built into the architecture to resolve sharp features caused by small parameters~\citep{zhuang2025twoscale}. The second is \emph{translation invariance}. The
convolution is the same at every point, so it cannot treat a point next to an interface differently from a point
inside one material.

Existing extensions address these limitations only in part. One group adds a local path with fixed weights: a U-Net in
U-FNO~\citep{wen2022ufno}, local integral and differential kernels in LocalNO~\citep{liu2024local}, local spectral
branches in LOGLO-FNO~\citep{kalimuthu2025}, or a convolutional network before the FNO~\citep{liu2025convfno}. Such a
path supplies fine scales, but after training its weights are the same at every point. A second group combines
branches through a data-dependent gate~\citep{li2026hgfno,zhou2026saot,ma2026uhno,bamdad2026hamno}. A gate changes how
much a branch contributes at a point, but not the relative weights of the neighbours of that point. A third group uses
kernels that depend on the data, as in graph neural operators~\citep{li2020gno,li2020mgno}, attention-based
operators~\citep{cao2021,liu2024hano,la2former2025} and local operators with state-dependent stencils or
gates~\citep{cheng2025fino,zhang2026lgno}. These models can adapt the coupling between points, but a kernel evaluated
separately on every edge costs much more than a shared stencil, and a purely local kernel needs a further mechanism to
couple distant points. The question is therefore how to adapt the coupling between neighbouring points to the solution
while keeping the global coupling of the FNO and the efficiency of convolutions.

We answer this question with the two-level graph-kernel Fourier neural operator (2L-GKFNO). Its structure is motivated
by two-level domain-decomposition methods~\citep{toselli2005}, in which a coarse problem carries information across the
whole domain and local problems resolve fine detail with the actual coefficient. A similar separation of scales
underlies variational multiscale and two-level reduced-order models~\citep{mou2021ddvms,park2026twolevel}, and Schwarz
methods have recently inspired two-level attention~\citep{kohler2026schwarz} and iterations with learned local
operators~\citep{huang2026sni}. In 2L-GKFNO the two levels act side by side in every layer. The coarse level is the
unchanged Fourier block. The fine level is a graph kernel that joins each grid point to its neighbours. The weight of
an edge is a learned stencil value, rescaled by one factor computed at the receiving point and one computed at the
sending point. Both factors are computed from the hidden field, that is, from the current representation of the
solution in the network. A neighbour across an interface can thus be weighted differently from a neighbour in the same
material. Since each factor depends on one end of the edge only, the kernel is evaluated exactly by a few convolutions
and pointwise products, and its cost grows linearly with the number of grid points.

The contributions of this paper are as follows.
\begin{itemize}
\item We introduce 2L-GKFNO, which adds to the global Fourier kernel of every layer a local graph kernel whose weights
depend on the hidden field at both ends of each edge, and which needs only a few additional convolutions.
\item We show that the model contains the FNO and the two-level FNO with a fixed local convolution (2L-FNO) as special
cases, and that training starts from the latter. We also define a control model, the two-level static-kernel FNO
(2L-SKFNO), with the same architecture and parameter count but a kernel that does not depend on the solution. It
separates the effect of solution dependence from that of additional parameters.
\item We compare FNO, 2L-FNO and 2L-GKFNO with the same code and training recipe on Darcy flow, at three resolutions
and in five coefficient regimes, and on the Navier--Stokes equations. 2L-GKFNO has a lower mean error than the FNO in
every case, and than 2L-FNO in every case except one coefficient regime; in some regimes the difference from 2L-FNO is
within the variation between training runs. On the Darcy benchmark, 2L-SKFNO recovers only a small part of the gain
over 2L-FNO.
\item We show that a fixed local convolution is not always beneficial: for a continuous coefficient without interfaces
it makes the FNO less accurate, whereas 2L-GKFNO remains more accurate than the FNO.
\end{itemize}

\Cref{sec:method} introduces the FNO, describes 2L-GKFNO and its properties, and relates it to existing operators.
\Cref{sec:exp} presents the numerical experiments and the computational cost. \Cref{sec:concl} summarises the findings
and the limitations.

\section{The two-level graph-kernel Fourier neural operator (2L-GKFNO)}\label{sec:method}

\subsection{Neural operators and the Fourier neural operator}\label{sec:fno}

Let $D\subset\R^d$ be a bounded domain in $d$ space dimensions, and let $\mathcal A$ and $\mathcal U$ be Banach spaces
of functions defined on $D$. The space $\mathcal A$ contains the inputs of a PDE, such as a coefficient, a forcing term
or an initial condition, and $\mathcal U$ contains its solutions. The solution operator $\mathcal S:\mathcal A\to
\mathcal U$ maps an input $a\in\mathcal A$ to the corresponding solution $u=\mathcal S(a)$. The inputs are random and
distributed according to a probability measure $\mu$ on $\mathcal A$. Operator learning seeks a parametric map
$\mathcal N_\theta:\mathcal A\to\mathcal U$ with parameters $\theta$ that approximates $\mathcal S$, by choosing
\begin{equation}\label{eq:risk}
  \theta^\ast=\arg\min_{\theta}\ \mathbb E_{a\sim\mu}\Big[\mathcal L\big(\mathcal N_\theta(a),\mathcal S(a)\big)\Big],
\end{equation}
where $\mathbb E_{a\sim\mu}$ is the expectation over the inputs and $\mathcal L:\mathcal U\times\mathcal U\to[0,\infty)$
is a loss that measures the discrepancy between a prediction and the true solution, for example the norm of their
difference relative to the norm of the solution. In practice $\mu$ is known only through a finite set of input--solution
pairs, and the expectation is replaced by an average over them (\cref{sec:common}).

A neural operator~\citep{li2020gno,kovachki2023} is a particular choice of $\mathcal N_\theta$ whose layers act on
functions rather than on a fixed vector of grid values, so that the same parameters can be applied to inputs given on
different grids. It consists of three parts. First, a lifting map $P_{\rm in}$ applies, at every point $x\in D$, one
learned linear map to the input value $a(x)$ and the coordinates $x$, and returns a hidden field
$v_0(x)=P_{\rm in}(a(x),x)\in\R^{C}$ with $C$ components, called channels. Second, $L$ layers update the hidden field;
layer $\ell$, for $\ell=0,\dots,L-1$, maps $v_\ell$ to
\begin{equation}\label{eq:layer}
  v_{\ell+1}(x)=\sigma\Big((\K_\ell v_\ell)(x)+W_\ell\,v_\ell(x)+b_\ell\Big),\qquad
  (\K_\ell v)(x)=\int_{D}\kappa_\ell(x,y)\,v(y)\,dy .
\end{equation}
Here $W_\ell\in\R^{C\times C}$ and $b_\ell\in\R^{C}$ are a learned matrix and bias that act on each point separately,
$\sigma$ is a nonlinear activation function applied componentwise (the GELU in this paper; it is
omitted in the last layer), and $\K_\ell$ is a kernel
integral operator with a learned kernel $\kappa_\ell(x,y)\in\R^{C\times C}$, which describes how strongly the hidden
field at a point $y$ influences the hidden field at a point $x$. Third, a projection map $P_{\rm out}$, a small
two-layer network applied at every point, maps the last hidden field to the prediction, $\hat u(x)=P_{\rm out}
(v_L(x))$. On a grid, the integral in \cref{eq:layer} becomes a sum over grid points. The kernel integral operator is
the only part of the network that couples different points of the domain, and the way $\kappa$ is parameterised
defines the type of neural operator. In the graph neural operator~\citep{li2020gno}, $\kappa(x,y)$ is the output of a
small network evaluated on the edges of a graph that joins nearby points; in attention-based
operators~\citep{cao2021,liu2024hano} it is a normalised product of learned features of $v(x)$ and $v(y)$; and in the
Fourier neural operator it is a convolution computed in Fourier space. All models in this paper have the structure
\cref{eq:layer} and differ only in the kernel integral operator; we drop the layer index $\ell$ from now on.

In the Fourier neural operator (FNO)~\citep{li2021fno} the kernel depends only on the offset between the two points,
$\kappa(x,y)=\kappa(x-y)$, so that $\K$ is a convolution, and the convolution is computed with the Fourier transform.
Let $\F$ denote the discrete Fourier transform on the grid, which maps a field $v$ to its Fourier coefficients
$\hat v_k\in\C^{C}$ indexed by the wavenumber $k\in\mathbb Z^d$, and let $\F^{-1}$ be its inverse. The FNO kernel
integral operator is
\begin{equation}\label{eq:fno}
  \K_F v=\F^{-1}\big(R\cdot\F v\big),\qquad (R\cdot\hat v)_k=\begin{cases}R_k\,\hat v_k, & k\in\mathcal M,\\ 0, &
  \text{otherwise},\end{cases}
\end{equation}
where $\mathcal M$ is the set of retained wavenumbers, the lowest $M$ modes in each dimension, and $R_k\in\C^{C\times C}$
is a learned complex matrix for each retained wavenumber $k$. With the fast Fourier transform, $\K_F$ costs
$O(N\log N)$ operations on a grid with $N$ points. The discrete Fourier transform treats the field as periodic;
for problems that are not periodic, the hidden field is extended by zero padding before the layers and cropped after
them, as in~\citet{li2021fno}. The operator is global, since every output point depends on every
input point, but it has two limitations that are relevant for multiscale problems: it neither produces nor transforms
content at wavenumbers outside $\mathcal M$, and it is the same at every point of the domain. 2L-GKFNO keeps $\K_F$
unchanged and adds a second, local level to it.

\subsection{2L-GKFNO}\label{sec:words}\label{sec:eqs}

We first identify the difficulties that the FNO faces on multiscale problems and describe how the 2L-GKFNO framework is constructed
to address them, and then define the framework.

\subsubsection{Limitations of the FNO and principles of the framework}\label{sec:motivation}

We consider operators of the type $a\mapsto u$ for $-\nabla\cdot(a\nabla u)=f$, where the coefficient $a$ may have
interfaces across which it jumps. The FNO layer \cref{eq:layer} with the kernel integral operator \cref{eq:fno} faces
three difficulties on such problems.

The first difficulty is spectral truncation. By construction, $\K_F$ maps every field into the span of the retained
modes $\mathcal M$: the part of its input with wavenumbers outside $\mathcal M$ is discarded, and nothing outside
$\mathcal M$ is produced. Content at higher wavenumbers can only be generated by the pointwise path $Wv+b$ and the
activation $\sigma$. When $a$ has interfaces, the solution is continuous but its gradient jumps across them, so its
Fourier coefficients decay slowly and a significant part of the solution lies outside $\mathcal M$. Together with the
tendency of neural networks to learn high frequencies slowly~\citep{rahaman2019,xu2019}, this leads to errors of the
FNO at fine scales~\citep{liu2024hano} and, in our tests, near interfaces (\cref{sec:darcy}).

The second difficulty is translation invariance. The FNO kernel depends only on the offset, $\kappa(x,y)=\kappa(x-y)$,
so the same operator is applied at every point of the domain. The local coupling of a variable-coefficient PDE does not
have this property. In a finite-volume discretisation of $-\nabla\cdot(a\nabla u)$ with mesh size $h$, for example,
the discrete operator at a cell $x$ is a sum over its neighbouring cells $y$ of the terms
$-\bar a(x,y)\,(u(y)-u(x))/h^2$, where $\bar a(x,y)$ is a mean of $a(x)$ and $a(y)$, for example the arithmetic or the
harmonic mean. The weight of the edge $(x,y)$ thus depends on the coefficient at both of its ends, and across an
interface it differs from the weight between two points of the same material. A translation-invariant kernel cannot
represent this dependence, and neither can a local convolution $\kappa(x,y)=W_{y-x}$ added to the FNO, as in the local
paths of U-FNO, LocalNO and LOGLO-FNO~\citep{wen2022ufno,liu2024local,kalimuthu2025}.

The third difficulty is the cost of adaptivity. Kernels that do depend on the data, such as the edge networks of graph
neural operators~\citep{li2020gno} or the query--key products of attention, must be evaluated on every edge of the
graph. For a graph neural operator with a neighbourhood of $(2r+1)^d$ points this means forming $(2r+1)^dN$ matrices of size $C\times C$ per layer,
which is substantially more costly than a convolution with a shared stencil, and long-range coupling then has to be obtained by other means, such
as a hierarchy of levels.

The 2L-GKFNO framework addresses these difficulties with four components. To retain efficient global coupling, which an
elliptic problem requires because its solution at a point depends on the data everywhere through the Green's function,
the Fourier block $\K_F$ is kept unchanged as a coarse level. To address spectral truncation, a second kernel integral
operator with compact support, $\kappa(x,y)=0$ for $y\notin\Nb_r(x)$, is added as a fine level; it acts on all
wavenumbers and costs $O(N)$ per layer. To address translation invariance, the kernel of the fine level is allowed to
depend on the offset and on the hidden field $v$ at both ends of each edge, which plays the role of the coefficient in
the layers of the network:
\begin{equation}\label{eq:general}
  \kappa(x,y)=\Phi\big(v(x),\,v(y),\,y-x\big),\qquad y\in\Nb_r(x).
\end{equation}
To keep the cost of this adaptivity at the level of a convolution, $\Phi$ is expanded in $Q$ terms that are separable
in the two endpoints,
\begin{equation}\label{eq:separable}
  \Phi\big(v(x),v(y),y-x\big)\approx\sum_{q=1}^{Q}\pi_q\big(v(x)\big)\,\rho_q\big(v(y)\big)\,W^q_{y-x},
\end{equation}
with scalar functions $\pi_q$ and $\rho_q$ of a single endpoint and matrix-valued stencils $W^q_\delta$ of the offset.
This form is expressive enough for the finite-volume example: the arithmetic mean has exactly this form with $Q=2$,
$\tfrac12(a(x)+a(y))=\tfrac12\,a(x)\cdot1+\tfrac12\cdot1\cdot a(y)$.
The harmonic mean is not separable for a general coefficient. For a medium with $P$ materials, however, any mean
$\bar a(x,y)$ is determined by the pair of materials at $x$ and $y$ and is therefore a sum of at most $P$ separable
terms. The factors chosen below are bounded, so they represent such weights approximately rather than exactly. Because each factor depends on one end of the edge
only, the operator can be applied by multiplying with one factor, convolving and multiplying with the other, at the
cost of $Q$ convolutions (\cref{prop:conv}).

Finally, the new level should not make training harder than for the FNO. We therefore let the receiver factors
$\pi_q(v(x))$ be nonnegative and sum to one, so that at each point the local kernel is a convex combination of the $Q$
stencils, and keep the sender factors $\rho_q(v(y))$ in a bounded interval around one, so that they can attenuate a neighbour, almost completely if needed, but can amplify it by at most a factor of two. Both factors are constant when their parameters are zero. At
initialisation the fine level is then an ordinary convolution, the model contains the FNO and the FNO with a fixed local
convolution as special cases (\cref{prop:special}), and training learns where the kernel should deviate from a fixed
stencil.

\subsubsection{The framework}\label{sec:framework}

We index the grid points by integer vectors, so that $y-x\in\mathbb Z^d$ is the offset between two grid points $x$ and
$y$ in grid cells, and $|\delta|_\infty$ denotes the largest absolute component of $\delta\in\mathbb Z^d$.

\begin{definition}[Local neighbourhood]
For a radius $r\in\mathbb N$, the neighbourhood of a grid point $x$ is $\Nb_r(x)=\{y:\ |y-x|_\infty\le r\}$, the
$(2r+1)^d$ grid points of the square (in three dimensions, the cube) of half-width $r$ centred at $x$. Joining every
grid point to the points of its neighbourhood defines the grid graph on which the local level acts.
\end{definition}

\begin{definition}[Solution-dependent graph kernel]\label{def:kernel}
Let $Q\in\mathbb N$, let $W^q_\delta\in\R^{C\times C}$ for $q=1,\dots,Q$ and $\delta\in\{-r,\dots,r\}^d$ be learned
stencils, and let $A_\pi,A_\rho\in\R^{Q\times C}$ and $c_\pi,c_\rho\in\R^Q$ be learned parameters. For a hidden field
$v$, define the receiver weights $\pi(x)=(\pi_1(x),\dots,\pi_Q(x))$ and the sender weights $\rho_q(y)$ by
\begin{equation}\label{eq:weights}
  \pi(x)=\operatorname{softmax}\big(A_\pi v(x)+c_\pi\big),\qquad
  \rho_q(y)=1+\tanh\big((A_\rho v(y)+c_\rho)_q\big),\qquad q=1,\dots,Q,
\end{equation}
where $(z)_q$ is the $q$-th component of $z\in\R^Q$ and $\operatorname{softmax}(z)_q=e^{z_q}/\sum_{q'=1}^Qe^{z_{q'}}$.
The solution-dependent graph kernel is
\begin{equation}\label{eq:kernel}
  \kappa(x,y)=\sum_{q=1}^{Q}\ \underbrace{\pi_q(x)}_{\text{receiver}}\;
  \underbrace{\rho_q(y)}_{\text{sender}}\;\underbrace{W^q_{\,y-x}}_{\text{stencil}},\qquad y\in\Nb_r(x),
\end{equation}
and the corresponding local kernel integral operator acts on a field $u$ by
\begin{equation}\label{eq:KG}
  (K_G[v]\,u)(x)=\sum_{y\in\Nb_r(x)}\kappa(x,y)\,u(y).
\end{equation}
\end{definition}

By construction $\pi_q(x)>0$ and $\sum_q\pi_q(x)=1$, and $\rho_q(y)\in(0,2)$. Near the boundary of the grid,
neighbours $y\in\Nb_r(x)$ that fall outside the grid (including the padded cells of \cref{sec:fno}) are omitted from the sum \cref{eq:KG}, which corresponds to
zero padding of the convolutions; in a periodic direction they are wrapped around. The argument $[v]$ indicates that the
operator depends on the hidden field $v$ through its weights, while it is linear in the field $u$ it is applied to.
The weights are computed from the hidden field of each layer, which carries information on both the input $a$ and
the solution; we use the term solution-dependent in this sense. The sum \cref{eq:KG} contains no quadrature weight, and
the stencils are indexed by grid cells. In contrast to the Fourier block, the trained fine level is therefore tied to
the grid spacing used in training.

\begin{definition}[2L-GKFNO]\label{def:layer}
A 2L-GKFNO layer is the layer \cref{eq:layer} with the kernel integral operator
\begin{equation}\label{eq:tl}
  \K[v]=\K_F+K_G[v],
\end{equation}
that is, $v\mapsto\sigma\big(\K_Fv+K_G[v]\,v+Wv+b\big)$, with $\K_F$ from \cref{eq:fno} and $K_G[v]$ from
\cref{def:kernel}. A 2L-GKFNO is a neural operator whose $L$ layers are 2L-GKFNO layers, each with its own parameters,
with the lifting and projection maps of \cref{sec:fno}. The parameters $A_\pi,A_\rho,c_\pi,c_\rho$ are initialised at
zero.
\end{definition}

\Cref{fig:layer}(a) shows a layer and \cref{fig:layer}(b) the neighbourhood of one grid point. The two levels of
\cref{eq:tl} are complementary: $\K_F$ is global but restricted to the modes in $\mathcal M$, and $K_G[v]$ is local but
acts on all wavenumbers and varies from point to point with the hidden field.

\begin{figure}[t]
\centering
\resizebox{\ifdim\width>\linewidth\linewidth\else\width\fi}{!}{%
\begin{tikzpicture}[
  font=\small, >={Latex[length=2mm,width=1.6mm]},
  op/.style={draw, line width=0.6pt, rounded corners=1.5pt, minimum height=9mm, minimum width=15mm, inner sep=3pt, align=center, fill=white},
  sub/.style={font=\scriptsize, align=center},
  grp/.style={draw, line width=0.5pt, dashed, rounded corners=4pt, inner xsep=4pt, inner ysep=4pt},
  lab/.style={font=\footnotesize\itshape, anchor=south west, inner sep=1pt},
  line/.style={line width=0.7pt, ->}]
  \node[circle, draw, line width=0.7pt, minimum size=8mm] (v) at (0,0) {$v$};
  \coordinate (split) at (1.1,0);
  \node[op] (fft)  at (3.0, 2.1) {$\F$};
  \node[op] (R)    at (5.6, 2.1) {$R_k$\\[-2pt]{\scriptsize $|k|\le M$}};
  \node[op] (ifft) at (8.2, 2.1) {$\F^{-1}$};
  \node[op] (rho) at (3.0, 0) {$\rho_q(v)\,\odot$\\[-2pt]{\scriptsize sender}};
  \node[op] (cv)  at (5.6, 0) {$W^q\ast$\\[-2pt]{\scriptsize $(2r{+}1)^d$ stencil}};
  \node[op] (pi)  at (8.2, 0) {$\textstyle\sum_q \pi_q(v)\,\odot$\\[-2pt]{\scriptsize receiver}};
  \node[op] (W) at (5.6,-2.0) {$W v + b$\\[-2pt]{\scriptsize pointwise}};
  \node[circle, draw, line width=0.7pt, minimum size=6.5mm, inner sep=0pt] (sum) at (10.6,0) {$+$};
  \node[op, minimum width=9mm] (sig) at (12.0,0) {$\sigma$};
  \node[circle, draw, line width=0.7pt, minimum size=8mm] (out) at (13.5,0) {$v'$};
  \draw[line width=0.7pt] (v) -- (split);
  \draw[line] (split) |- (fft);
  \draw[line] (split) -- (rho);
  \draw[line] (split) |- (W);
  \draw[line] (fft) -- (R); \draw[line] (R) -- (ifft); \draw[line] (ifft) -| (sum);
  \draw[line] (rho) -- (cv); \draw[line] (cv) -- (pi); \draw[line] (pi) -- (sum);
  \draw[line] (W) -| (sum);
  \draw[line] (sum) -- (sig); \draw[line] (sig) -- (out);
  \fill (split) circle (1.6pt);
  \coordinate (tap) at (1.55,0);
  \draw[line width=0.5pt, densely dotted] (tap) -- (1.55,-0.95) -- (8.2,-0.95);
  \draw[line width=0.5pt, densely dotted, ->] (3.0,-0.95) -- (rho.south);
  \draw[line width=0.5pt, densely dotted, ->] (8.2,-0.95) -- (pi.south);
  \node[font=\scriptsize, fill=white, inner sep=1pt] at (5.6,-0.95) {weights computed from $v$};
  \fill (tap) circle (1.2pt);
  \node[grp, fit=(fft)(R)(ifft)] (G1) {};
  \node[lab] at (G1.north west) {coarse level: FNO Fourier block (global)};
  \node[grp, fit=(rho)(cv)(pi)] (G2) {};
  \node[lab] at (G2.north west) {fine level: graph kernel $K_G[v]$ (local)};
\end{tikzpicture}}\\[2pt]
{\small (a) One 2L-GKFNO layer}\\[10pt]
\begin{tikzpicture}[scale=0.40]
  \fill[gray!12] (1.6,1.6) rectangle (8.4,8.4);
  \draw[line width=0.4pt, gray!70] (1.6,1.6) rectangle (8.4,8.4);
  \foreach \i in {0,...,10} \foreach \j in {0,...,10} \fill[gray!55] (\i,\j) circle (2.0pt);
  \foreach \i in {2,...,8} \foreach \j in {2,...,8} {\draw[black!75, line width=0.3pt] (5,5)--(\i,\j); \fill[black] (\i,\j) circle (2.4pt);}
  \draw[black, fill=white, line width=1pt] (5,5) circle (6pt);
  \fill[black] (5,5) circle (3pt);
  \draw[very thick, dashed] (3.5,-0.2)--(3.5,10.2);
  \node[font=\scriptsize, anchor=east, align=right] at (-0.3,5.0) {material\\interface};
  \draw[->, line width=0.5pt] (-0.25,5.0) -- (3.35,5.0);
  \node[font=\scriptsize] at (5,11.0) {receiver $x$: weights $\pi_q(v(x))$};
  \node[font=\scriptsize] at (5,-1.1) {senders $y\in\Nb_3(x)$: weights $\rho_q(v(y))$, stencils $W^q_{y-x}$};
\end{tikzpicture}\\[2pt]
{\small (b) The neighbourhood of one grid point}
\caption{(a) One 2L-GKFNO layer. Top: the Fourier block of the FNO, unchanged (coarse level). Middle: the graph kernel
(fine level), computed as $Q$ convolutions between pointwise sender and receiver weights; the dotted line indicates
that these weights are computed from the current state $v$. Bottom: the pointwise path of the FNO. In 2L-FNO the
middle path is a single convolution without the weights. (b) The neighbourhood $\Nb_r(x)$ of one grid point used by
the fine level ($r=3$, $49$ edges). Every edge carries the weight $\sum_q\pi_q(v(x))\rho_q(v(y))W^q_{y-x}$, so
neighbours on the far side of an interface (dashed line) can be weighted differently from neighbours in the same
material; 2L-FNO uses the same weight $W_{y-x}$ for all of them.}
\label{fig:layer}
\end{figure}

Because the receiver weight depends only on $x$ and the sender weight only on $y$, the local operator can be written
with two elementary operators. For a scalar field $f$, let $M_f$ be the multiplication operator $(M_fu)(x)=f(x)u(x)$,
and for a stencil $w$, let $C_w$ be the convolution $(C_wu)(x)=\sum_{y\in\Nb_r(x)}w_{y-x}u(y)$. Then
\cref{eq:kernel,eq:KG} give
\begin{equation}\label{eq:pc}
  K_G[v]=\sum_{q=1}^{Q} M_{\pi_q}\;C_{W^q}\;M_{\rho_q} ,
\end{equation}
a sum of convolutions between multiplications. Operators of this form are called product--convolution
operators~\citep{busby1981,nagy1998}; in 2L-GKFNO the multipliers are functions of the hidden field.

\begin{remark}[Connection to two-level Schwarz methods]
For a linear system with matrix $A$, obtained for example by discretising an elliptic PDE, a two-level additive
Schwarz method~\citep{toselli2005} approximates $A^{-1}$ by
\begin{equation}\label{eq:schwarz}
  M^{-1}=R_0^{\mathsf T}A_0^{-1}R_0+\sum_{e}R_e^{\mathsf T}\tilde A_e^{-1}R_e .
\end{equation}
In the first term, $R_0$ restricts a vector to a coarse space of a few smooth functions and $A_0=R_0AR_0^{\mathsf T}$
is the corresponding coarse problem; this term carries information across the whole domain. In the sum, $e$ runs over
overlapping subdomains, $R_e$ restricts a vector to subdomain $e$ and $\tilde A_e$ is the local problem there; these
terms resolve fine detail and use the actual coefficient in each subdomain. The operator \cref{eq:tl} has the same
additive form: $\K_F$ acts globally on the coarse space of low Fourier modes, and $K_G[v]$ is a sum of local operators
on the overlapping neighbourhoods $\Nb_r(x)$ whose action depends on the local state, as $\tilde A_e$ depends on the
local coefficient. The analogy is structural; the network does not approximate $A^{-1}$.
\end{remark}

To separate the effect of locality from that of solution dependence we use two reference models that share the code
of 2L-GKFNO. The two-level FNO with a fixed local level (2L-FNO) uses the kernel integral operator
\begin{equation}\label{eq:2lfno}
  \K=\K_F+C_W ,
\end{equation}
with one learned stencil $W_\delta\in\R^{C\times C}$, $\delta\in\{-r,\dots,r\}^d$, the same at every point. The
two-level static-kernel FNO (2L-SKFNO) is the network of \cref{def:layer} with $A_\pi,A_\rho,c_\pi,c_\rho$ kept at
zero, so that the receiver and sender weights are constant and the local kernel does not change with the solution; it has the architecture and parameter count of 2L-GKFNO, but
the $2Q(C+1)$ weight parameters of each layer are not trained. Together with the FNO these models form a ladder (\cref{tab:ladder}) in which each
step adds one ingredient, so that each comparison isolates one effect.

\begin{table}[h]
\centering
\caption{The four models compared in this paper. Each row adds one ingredient to the row above.}
\label{tab:ladder}
\small
\begin{tabular}{@{}p{3.1cm}p{6.2cm}p{4.6cm}@{}}
\toprule
model & layer & isolates\\
\midrule
FNO~\citep{li2021fno} & Fourier block + pointwise path & reference\\
2L-FNO & FNO + one \emph{fixed} local convolution (the same stencil at every point) & effect of a local level\\
2L-SKFNO (static kernel) & 2L-GKFNO with receiver and sender weights kept constant, so the local kernel is the same everywhere (same parameters as 2L-GKFNO) & effect of extra parameters\\
\textbf{2L-GKFNO} & FNO + local graph kernel with solution-dependent weights & effect of solution dependence\\
\bottomrule
\end{tabular}
\end{table}

\subsection{Properties}\label{sec:props}

The next three results make the computational and initialisation properties motivated in \cref{sec:motivation} precise and give the cost.
In them, $\ast$ denotes the discrete convolution with a $(2r+1)^d$-point stencil, $W\ast u=C_Wu$, and $\odot$ the
pointwise product of a scalar field with a vector field, $(f\odot u)(x)=f(x)\,u(x)$.

\begin{proposition}[Exact evaluation by $Q$ convolutions]\label{prop:conv}
For every $u$,
\[
  K_G[v]\,u=\sum_{q=1}^{Q}\pi_q(v)\odot\Big(W^q\ast\big(\rho_q(v)\odot u\big)\Big).
\]
\end{proposition}
\begin{proof}
By \cref{eq:kernel,eq:KG},
$\sum_y\sum_q\pi_q(x)\rho_q(y)W^q_{y-x}u(y)=\sum_q\pi_q(x)\sum_yW^q_{y-x}\big(\rho_q(y)u(y)\big)$, and the inner
sum is the convolution of $W^q$ with $\rho_q\odot u$ evaluated at $x$.
\end{proof}

\begin{proposition}[The models are nested]\label{prop:special}
\begin{enumerate}[nosep,label=(\alph*)]
\item If $W^q\equiv0$ for all $q$, a 2L-GKFNO layer is an FNO layer.
\item If $A_\pi=A_\rho=0$ and $c_\pi=c_\rho=0$, then $\pi_q=1/Q$, $\rho_q=1$ and $K_G=C_{\bar W}$ with
$\bar W=\frac1Q\sum_qW^q$: a 2L-GKFNO layer is a 2L-FNO layer. This holds at initialisation and throughout training
for 2L-SKFNO.
\end{enumerate}
\end{proposition}
\begin{proof}
Substitute in \cref{eq:kernel,eq:weights}; $\operatorname{softmax}(0)=1/Q$ and $1+\tanh(0)=1$.
\end{proof}

Part (b) is the basis of the experimental comparison: 2L-SKFNO has the parameters of 2L-GKFNO but represents only
2L-FNO layers, so any difference between 2L-SKFNO and 2L-GKFNO comes from the solution-dependent weights.
The comparison has two limits. Since 2L-SKFNO represents only 2L-FNO layers, its additional parameters do not enlarge
the set of functions it can represent, and the comparison does not show how a fixed local level with more capacity, for
example a larger radius, would perform. It also does not separate the receiver weights from the sender weights.

\begin{proposition}[Cost]\label{prop:cost}
Let $N$ be the number of grid points. The fine level of one layer costs $O\big(Q(2r+1)^dC^2N\big)$ operations, on top
of $O(CN\log N+C^2M^d)$ for the Fourier block, and has $Q(2r+1)^dC^2+2Q(C+1)$ parameters. For fixed $Q$, $r$ and $C$
the fine level is linear in $N$.
\end{proposition}
\begin{proof}
By \cref{prop:conv}, the fine level consists of two pointwise maps with $Q$ outputs and $Q$ pointwise scalings
($O(QCN)$), and $Q$ convolutions with $(2r+1)^d$-point stencils and $C\times C$ weights. The parameter count follows
from \cref{eq:kernel,eq:weights}.
\end{proof}

By contrast, a graph neural operator kernel~\citep{li2020gno} of the form
$\kappa(x,y)=\mathrm{MLP}_\theta(x,y,a(x),a(y))\in\R^{C\times C}$, where $\mathrm{MLP}_\theta$ is a small network,
evaluates that network on every one of the $(2r+1)^dN$ edges. \Cref{alg:layer} summarises one 2L-GKFNO layer.

\begin{algorithm}[t]
\caption{One 2L-GKFNO layer.}
\label{alg:layer}
\DontPrintSemicolon
$g\leftarrow\F^{-1}(R\cdot\F v)$ \tcp*{coarse level}
$\pi\leftarrow\operatorname{softmax}_q(A_\pi v+c_\pi)$,\ \ $\rho\leftarrow1+\tanh(A_\rho v+c_\rho)$ \tcp*{receiver, sender}
$h\leftarrow\sum_{q=1}^{Q}\pi_q\odot\operatorname{conv}_{W^q}(\rho_q\odot v)$ \tcp*{fine level}
\Return $\sigma(g+h+Wv+b)$\;
\end{algorithm}

\subsection{Relation to other operators}\label{sec:compare}

\Cref{tab:diff} summarises how 2L-GKFNO differs from related operators. Models that add a local path to the FNO,
such as U-FNO, LocalNO and LOGLO-FNO, are two-level models of the 2L-FNO type: the weights of their local path are the same at every point, whereas the local weights of 2L-GKFNO change with the
solution. A closely related recent model is HGFNO~\citep{li2026hgfno}, which also runs a graph branch beside the Fourier block in every layer. There, the graph
features give a bounded scalar gate $m(x)$ that multiplies the pointwise path, $v\mapsto\sigma(\F^{-1}(R\cdot\F v)+
m(x)\odot Wv+b)$; the local coupling between neighbours is not changed. In 2L-GKFNO the solution enters the weight of
every edge of the stencil through the receiver and sender weights. SAOT~\citep{zhou2026saot} similarly gates two
parallel global branches (wavelet and Fourier attention) rather than adapting a local kernel. U-HNO~\citep{ma2026uhno} and
HAMNO~\citep{bamdad2026hamno} gate a local branch against a Fourier branch at every point. In the notation of
\cref{eq:kernel}, a gate on a local branch is a receiver weight without a sender weight. FINO~\citep{cheng2025fino}
and LGNO~\citep{zhang2026lgno} learn state-dependent local stencils, by an input-dependent gate on a fixed stencil or by
a small network that outputs the stencil coefficients, but have no global Fourier level: distant points are coupled through an encoder--decoder in FINO and through time
stepping in LGNO. Graph neural operators (GNO, MGNO) compute
a full kernel matrix for every edge with a network, from the input coefficient and the coordinates, and must reach
long distances through the graph itself. 2L-GKFNO instead factorises the edge dependence into receiver and sender
weights times shared stencils, so it costs only convolutions; its weights depend on the hidden state of each layer;
and long-range coupling is left to the Fourier level. GINO also combines graph and Fourier operators, but one after
the other rather than side by side in each layer. Finally, in attention-based operators (Galerkin transformer, HANO,
LA2Former) the edge weights are normalised products of query and key features. 2L-GKFNO has no normalisation over
neighbours and keeps an explicit stencil for the relative position. The closest kernel form is the pixel-adaptive
convolution of computer vision~\citep{su2019pac}, which modulates a stencil by a fixed Gaussian of feature
differences; 2L-GKFNO learns the modulation and factorises it so that it is exactly a few convolutions.

\begin{table}[t]
\centering
\caption{Kernel structure of 2L-GKFNO and related operators. ``Global'': every output point depends on every input
point within one layer.}
\label{tab:diff}
\small
\resizebox{\ifdim\width>\linewidth\linewidth\else\width\fi}{!}{%
\begin{tabular}{@{}>{\raggedright\arraybackslash}p{5.2cm}>{\raggedright\arraybackslash}p{4.4cm}>{\raggedright\arraybackslash}p{1.7cm}>{\raggedright\arraybackslash}p{2.6cm}>{\raggedright\arraybackslash}p{2.4cm}@{}}
\toprule
model & kernel & global & varies with the solution & cost per layer\\
\midrule
FNO~\citep{li2021fno} & Fourier convolution, lowest modes & yes & no & FFT\\
GNO~\citep{li2020gno}, MGNO~\citep{li2020mgno} & network per edge (single or multilevel graph) & MGNO only & yes (input) & network per edge\\
GINO~\citep{li2023gino} & graph $\to$ Fourier $\to$ graph, in sequence & yes & yes & graph + FFT\\
U-FNO~\citep{wen2022ufno}, LocalNO~\citep{liu2024local}, LOGLO-FNO~\citep{kalimuthu2025} & Fourier + fixed local path & yes & no & FFT + local\\
HANO~\citep{liu2024hano} & hierarchical local attention & yes (levels) & yes (attention) & linear\\
HGFNO~\citep{li2026hgfno} & Fourier + graph-gated pointwise path & yes & gate only (per point) & FFT + graph\\
SAOT~\citep{zhou2026saot} & wavelet + Fourier attention, gated & yes & gate and attention & linear attention\\
U-HNO~\citep{ma2026uhno}, HAMNO~\citep{bamdad2026hamno} & Fourier + local branch, gated & yes & gate (per point) & FFT + local\\
FINO~\citep{cheng2025fino}, LGNO~\citep{zhang2026lgno} & learned local stencil, state-dependent & no & yes (stencil) & local conv.\\
2L-FNO & Fourier + fixed local convolution & yes & no & FFT + one conv.\\
\textbf{2L-GKFNO} & Fourier + local graph kernel & \textbf{yes} & \textbf{yes (state, per edge)} & \textbf{FFT + few conv.}\\
\bottomrule
\end{tabular}}
\end{table}

\section{Numerical experiments}\label{sec:exp}

We test the method on three problems: Darcy flow on the standard benchmark (\cref{sec:darcy}), Darcy flow in five
coefficient regimes (\cref{sec:family}), and the Navier--Stokes equations (\cref{sec:ns}). Each
problem is presented in the same order: the problem, the settings, the numerical results and a discussion.
\Cref{sec:common} first describes what the three have in common, and \cref{sec:cost} reports the computational cost.

\subsection{Common setting}\label{sec:common}

\paragraph{Models} We compare the four models of \cref{tab:ladder}: FNO, 2L-FNO (FNO plus one fixed local
convolution), 2L-SKFNO (2L-GKFNO with a static kernel and the same parameters) and 2L-GKFNO. The local stencil of
2L-FNO has the same size as those of 2L-GKFNO. All models share the code, the data, the training recipe and the distributions from which the parameters are
initialised. For a given seed, 2L-SKFNO and 2L-GKFNO start from identical parameters and see the same batches; the other
models draw different random numbers, so equal seeds are not paired runs. 2L-SKFNO is trained only on the Darcy
benchmark at $s=85$.  Our FNO follows the October 2021 release of the code
of~\citet{li2021fno}.
 Reading the
results along this ladder answers two questions: whether a local level reduces the error (FNO against 2L-FNO), and whether
making the local level depend on the solution helps beyond locality and parameter count (2L-FNO and 2L-SKFNO
against 2L-GKFNO). The comparison is
deliberately restricted to this ladder. It isolates the effect of each ingredient, but it does not rank 2L-GKFNO
against other local or adaptive operators, such as LocalNO, U-FNO or HANO. We do not quote their published errors next
to ours, because the errors reported for the same model differ considerably between implementations. For the Burgers
equation on $1024$ grid points, for example, the error of the FNO is $1.60\times10^{-2}$ in~\citet{li2021fno} and
$3.8\times10^{-3}$ in~\citet{gupta2021mwt}.

\paragraph{Training} We use the recipe of~\citet{li2021fno} without retuning: Adam~\citep{kingma2015} with learning
rate $10^{-3}$ and weight decay $10^{-4}$, the learning rate halved every $100$ epochs, $500$ epochs, the relative $L^2$ training loss defined below, and Gaussian normalisation of inputs and outputs. A \emph{seed} fixes the random initialisation and
the order of the training batches. Each Darcy model is trained with two seeds and we report their mean; each
Navier--Stokes model is trained with one seed. Two seeds do not
support a reliable standard deviation, so we list the error of each seed for all Darcy problems
(\cref{tab:darcy,tab:res,tab:seeds}) and do not interpret
differences of a few percent between 2L-FNO and 2L-GKFNO unless they are consistent across problems or seeds. The radius $r$ and the number of terms $Q$ were not tuned: $r=3$ in two dimensions, $r=1$ in space--time and $Q=2$ are the
only values trained. The choice $Q=2$ is the smallest that can represent the arithmetic mean of \cref{sec:motivation}.
 All runs used one Apple M4 Max GPU (PyTorch, MPS backend).
\Cref{tab:hyper} lists the model sizes.

\begin{table}[!htbp]
\centering
\caption{Model configurations. Values not listed are those of the FNO in~\citet{li2021fno}.}
\label{tab:hyper}
\small
\resizebox{\ifdim\width>\linewidth\linewidth\else\width\fi}{!}{%
\begin{tabular}{@{}lll@{}}
\toprule
 & Darcy (\cref{sec:darcy,sec:family}) & Navier--Stokes (\cref{sec:ns})\\
\midrule
layers $L$, channels $C$, Fourier modes $M$ & $4$, $32$, $12$ & $4$, $20$, $8$ (in $x,y,t$)\\
domain padding & $9$ cells & $6$ steps in $t$\\
local neighbourhood ($r$) & $7\times7$ ($r=3$) & $3\times3\times3$ ($r=1$), periodic in $x,y$\\
number of stencils $Q$ & $2$ & $2$\\
batch size & $20$ & $10$\\
parameters: FNO / 2L-FNO / 2L-GKFNO & $2.37$M / $2.57$M / $2.77$M & $6.56$M / $6.60$M / $6.65$M\\
\bottomrule
\end{tabular}}
\end{table}

\paragraph{Error measures} The main measure is the \emph{relative $L^2$ test error}, the mean over the test set of
$\|\hat u-u\|_{\ell^2}/\|u\|_{\ell^2}$ after the last epoch, where $\|\cdot\|_{\ell^2}$ is the Euclidean norm of the
grid values. The same relative error, averaged over the $N_{\rm tr}$ training pairs $(a_j,u_j)$, is the training loss,
$\frac1{N_{\rm tr}}\sum_j\|\mathcal N_\theta(a_j)-u_j\|_{\ell^2}/\|u_j\|_{\ell^2}$; it is the empirical version of
\cref{eq:risk}. When we say that one model changes the error by a certain percentage, we mean the relative difference
of these errors, so a negative change means a more accurate model. To see whether a gain is spread over the test set
or due to a few samples, we also count the fraction of test samples on which one model is more accurate than another.

\subsection{Test problem 1: Darcy flow}\label{sec:darcy}

\begin{figure}[!htbp]
\centering
\includegraphics[width=0.82\linewidth]{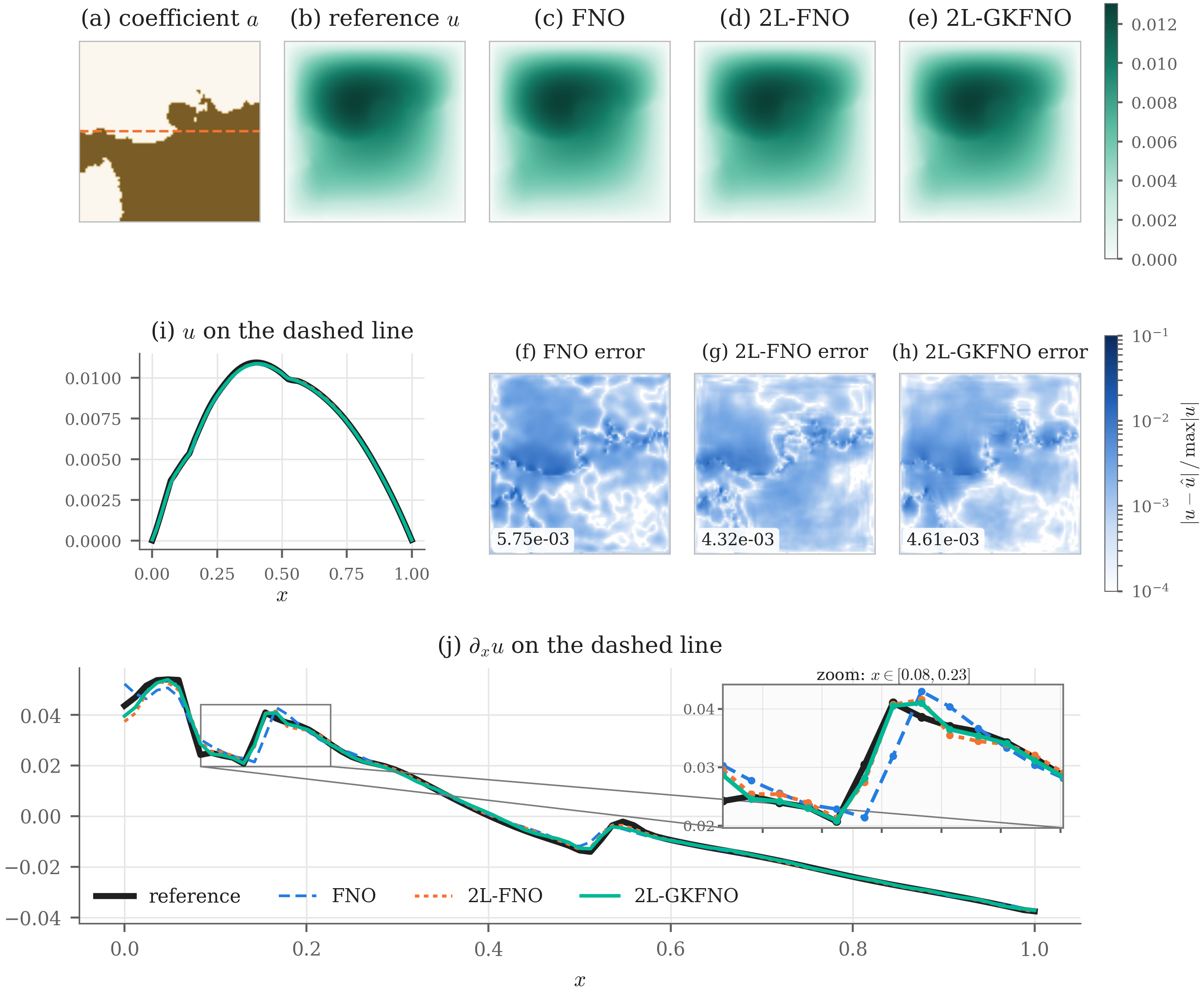}
\caption{Darcy flow, $s=85$, seed 0: the test sample with the median error ratio 2L-GKFNO/FNO. (a) Coefficient (light:
$a=3$, dark: $a=12$); the dashed line marks the slice used in (i, j). (b) Reference solution and (c--e) predictions of
FNO, 2L-FNO and 2L-GKFNO, on one colour scale. (f--h) Pointwise error divided by $\max|u|$, on one logarithmic colour
scale; the box gives the relative $L^2$ error of this sample. (i) Solution and (j) its derivative along the dashed
line; the inset enlarges the interior region where the FNO derivative error is largest (dots are grid points).}
\label{fig:darcy_fields}
\end{figure}

The steady Darcy equation models pressure-driven flow through a porous medium with permeability $a(x)$:
\begin{equation}\label{eq:darcy}
  -\nabla\cdot\big(a(x)\nabla u(x)\big)=1\ \ \text{in } D=(0,1)^2,\qquad u=0\ \ \text{on }\partial D .
\end{equation}
We learn the map from the coefficient $a$ to the solution $u$. In the benchmark of~\citet{li2021fno}, $a$ takes the
value $12$ where a Gaussian random field $g\sim\mathcal N(0,(-\Delta+9I)^{-2})$ is positive and $3$ elsewhere, so the
coefficient is piecewise constant with a random interface between two materials (\cref{fig:darcy_fields}(a)). The
solution is continuous, but its gradient jumps across the interface, so it has fine-scale features there.

The solutions are computed with a second-order finite-difference scheme on a $421\times421$ grid~\citep{li2021fno} and
subsampled to $s=85$, $141$ and $211$ points per direction. We use $1000$ samples for training and $100$ further
samples for testing, and each model is trained and tested at the same resolution. The local neighbourhood is kept at
$7\times7$ grid cells at all resolutions, so it covers a smaller physical region at higher resolution.

\begin{figure}[!htbp]
\centering
\includegraphics[width=0.82\linewidth]{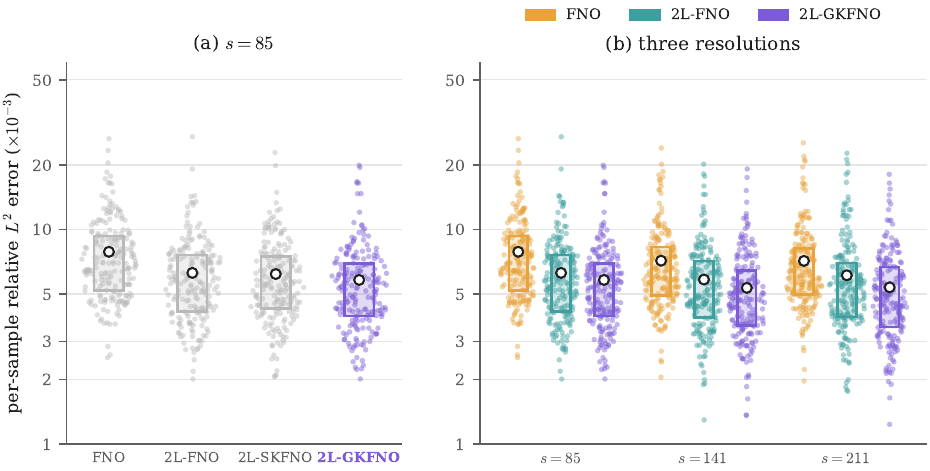}
\caption{Darcy flow: relative $L^2$ error of every test sample (both seeds pooled, $200$ dots per model; logarithmic
axis). The dots are spread sideways in proportion to how densely the errors are packed; the box spans the middle half of
the samples and the open circle is the mean, the value reported in \cref{tab:darcy,tab:res}. (a) The four models at $s=85$. (b) FNO,
2L-FNO and 2L-GKFNO, from left to right in each group, at three resolutions.}
\label{fig:darcy_errors}
\end{figure}

\Cref{tab:darcy} compares the four models at $s=85$, and \cref{fig:darcy_errors}(a) shows the error of every test sample.
Adding a fixed local convolution lowers the error of the FNO by $20.3\%$, and 2L-GKFNO lowers it by $26.1\%$. The error of
2L-GKFNO is $7.3\%$ below that of 2L-FNO, and it is the lower of the two for both seeds. 2L-SKFNO has the same number of
parameters as 2L-GKFNO, but its error is only $1.2\%$ below that of 2L-FNO. We therefore attribute most of the difference
between 2L-FNO and 2L-GKFNO at this resolution to the solution-dependent weights and only a small part to the additional
parameters.

\begin{table}[!htbp]
\centering
\caption{Darcy flow, $s=85$: relative $L^2$ test error for each seed and their mean. The last two columns give the
change of the mean relative to the FNO and to 2L-FNO.}
\label{tab:darcy}
\small
\begin{tabular}{@{}lrccrr@{}}
\toprule
model & params & seed 0 / seed 1 & mean & vs FNO & vs 2L-FNO\\
 & & ($\times10^{-3}$) & ($\times10^{-3}$) & & \\
\midrule
FNO & 2.37M & $7.58$ / $8.17$ & $7.87$ & -- & $+25.4\%$\\
2L-FNO & 2.57M & $6.20$ / $6.35$ & $6.28$ & $-20.3\%$ & --\\
2L-SKFNO & 2.77M & $6.35$ / $6.05$ & $6.20$ & $-21.2\%$ & $-1.2\%$\\
\textbf{2L-GKFNO} & 2.77M & $\mathbf{5.96}$ / $\mathbf{5.68}$ & $\mathbf{5.82}$ & $\mathbf{-26.1\%}$ & $\mathbf{-7.3\%}$\\
\bottomrule
\end{tabular}
\end{table}

The advantage over 2L-FNO is modest on individual samples. 2L-GKFNO is more accurate than the FNO on $83\%$ and $95\%$ of
the test samples for seeds 0 and 1, and more accurate than 2L-FNO on $54\%$ and $71\%$. The difference between the mean
errors of 2L-FNO and 2L-GKFNO is also comparable to the change of the FNO error from one seed to the other. It has the same
sign for both seeds, but its size is uncertain.

Our FNO error at $s=85$ ($7.87\times10^{-3}$) is lower than the $1.08\times10^{-2}$ reported in~\citet{li2021fno}.
The article describes a network with ReLU activation and batch normalisation, while the released code that we follow
uses GELU activation, no batch normalisation and domain padding. These changes are a likely reason for the lower error,
but we did not test them one by one.

At the higher resolutions $s=141$ and $211$, 2L-GKFNO again has the lowest error for both seeds
(\cref{tab:res} and \cref{fig:darcy_errors}(b)). It lowers the error of the FNO by $25$--$26\%$ at all three
resolutions, while the gain of 2L-FNO falls from $20.3\%$ at $s=85$ to $14.3\%$ at $s=211$. The margin of 2L-GKFNO over
2L-FNO therefore grows from $7.3\%$ to $12.1\%$. A possible reason is that the neighbourhood is fixed in grid cells. At
higher resolution, a fixed stencil covers a smaller physical region and reduces the error less, while the
solution-dependent weights can still adapt the coupling. We did not test this explanation, for example by scaling the
radius with the resolution. Since 2L-SKFNO was not trained at these resolutions, we also cannot say how much of the larger
margin comes from the solution-dependent weights.

\begin{table}[!htbp]
\centering
\caption{Darcy flow at three resolutions: relative $L^2$ test error ($\times10^{-3}$). Top: seed 0 / seed 1. Bottom: mean of the two seeds, in brackets
the change relative to the FNO. Last row: change of the mean of 2L-GKFNO relative to 2L-FNO.}
\label{tab:res}
\small
\begin{tabular}{@{}lccc@{}}
\toprule
 & $s=85$ & $s=141$ & $s=211$\\
\midrule
\multicolumn{4}{@{}l}{seed 0 / seed 1}\\
FNO & $7.58$ / $8.17$ & $7.05$ / $7.26$ & $7.02$ / $7.26$\\
2L-FNO & $6.20$ / $6.35$ & $5.55$ / $6.14$ & $5.87$ / $6.36$\\
\textbf{2L-GKFNO} & $\mathbf{5.96}$ / $\mathbf{5.68}$ & $\mathbf{5.03}$ / $\mathbf{5.65}$ & $\mathbf{5.53}$ / $\mathbf{5.22}$\\
\midrule
\multicolumn{4}{@{}l}{mean}\\
FNO & $7.87$ & $7.16$ & $7.14$\\
2L-FNO & $6.28$ ($-20.3\%$) & $5.85$ ($-18.3\%$) & $6.12$ ($-14.3\%$)\\
\textbf{2L-GKFNO} & $\mathbf{5.82}$ ($\mathbf{-26.1\%}$) & $\mathbf{5.34}$ ($\mathbf{-25.3\%}$) & $\mathbf{5.37}$ ($\mathbf{-24.7\%}$)\\
\midrule
2L-GKFNO vs 2L-FNO & $-7.3\%$ & $-8.6\%$ & $-12.1\%$\\
\bottomrule
\end{tabular}
\end{table}

\Cref{fig:darcy_fields} shows the test sample whose error ratio 2L-GKFNO/FNO is the median over the test set. The three
predictions (c--e) look the same as the reference (b), so we compare their errors (f--h). The FNO error is largest along
the interface between the two materials, where the gradient of $u$ jumps, and both two-level models reduce it there. On this
sample 2L-FNO is slightly more accurate than 2L-GKFNO, so the average advantage of 2L-GKFNO does not hold for every sample.
Along a line that crosses the interface, all models reproduce the solution well (i). The differences appear in its
derivative (j), which has kinks where the line crosses the interface. In the region enlarged in the inset, the FNO smooths
the jump and places it one grid cell late, while 2L-FNO and 2L-GKFNO follow the reference.

The averages over the test set and both seeds also show that the FNO error is largest near the interfaces. Relative to
$\max|u|$, its mean pointwise error is $6.0\times10^{-3}$ in the grid cells next to an interface and $1.7\times10^{-3}$ at a
distance of nine or more cells. Next to the interface, 2L-FNO lowers this error by $25\%$ and 2L-GKFNO by $29\%$. We also
split the error by wavenumber at $|k|=12$, close to the cut-off $M=12$ of the Fourier block. 2L-FNO lowers the
root-mean-square relative error of the FNO by $18\%$ below this value and by $38\%$ above it, so the local level acts most
strongly on the scales that the Fourier block truncates. The further gain of 2L-GKFNO over 2L-FNO is spread more evenly. It
is $7\%$ below and $8\%$ above $|k|=12$, and $6\%$ next to an interface and $9\%$ far from it.

\begin{figure}[!htbp]
\centering
\includegraphics[width=0.82\linewidth]{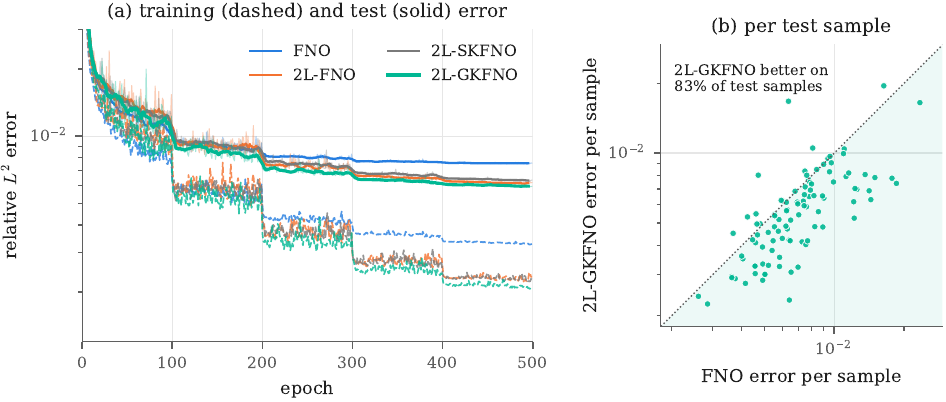}
\caption{Darcy flow, $s=85$, seed 0. (a) Relative $L^2$ error during training: test error (solid; thin: per epoch,
thick: moving average over $9$ epochs) and training error (dashed). Dotted vertical lines mark the learning-rate
decays. (b) Test error of each sample, 2L-GKFNO against the FNO; points in the shaded region below the diagonal are
samples on which 2L-GKFNO is more accurate.}
\label{fig:darcy_training}
\end{figure}

\Cref{fig:darcy_training}(a) shows the errors during training, with steps at the learning-rate decays. At the end of
training, 2L-GKFNO has a lower training error than the FNO ($2.1\times10^{-3}$ against $3.3\times10^{-3}$) and also a lower
test error, and the gap between the two is not larger than for the FNO. \Cref{fig:darcy_training}(b) compares the two models
sample by sample.

\subsection{Test problem 2: Darcy flow in five coefficient regimes}\label{sec:family}

\begin{figure}[!htbp]
\centering
\includegraphics[width=0.82\linewidth]{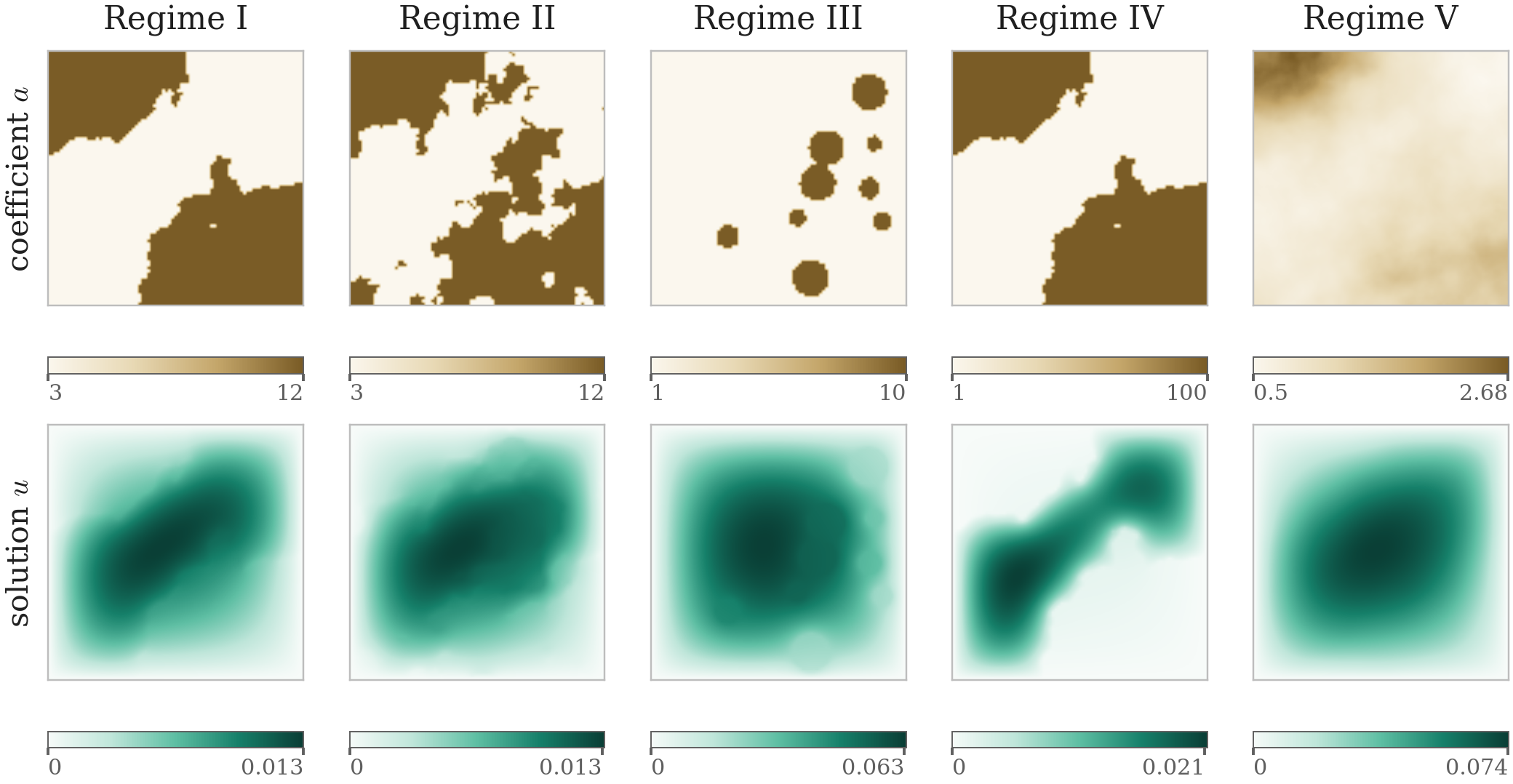}
\caption{The five coefficient regimes of \cref{tab:regimes}: one test sample each. Top: coefficient $a$; bottom: the
reference solution $u$ computed by the finite-difference solver. Regimes I and IV share the same random interface and
differ only in the values of $a$.}
\label{fig:regimes}
\end{figure}

The benchmark of \cref{sec:darcy} uses one type of coefficient. To test whether the conclusions depend on the
coefficient, we solve \cref{eq:darcy} in five \emph{regimes} that differ in regularity, contrast and
the scale of the interfaces (\cref{tab:regimes}). Let $\mathcal G_{\tau}=\mathcal N(0,\tau^2(-\Delta+\tau^2I)^{-2})$, with
homogeneous Neumann boundary conditions and zero spatial mean, denote a Gaussian random field whose correlation length
decreases as $\tau$ grows. Regimes I, II and IV are two-phase media, in which $a$ takes one value where a sample of
$\mathcal G_\tau$ is positive and another where it is negative. Regime III places round inclusions in a background. Regime V
has a continuous coefficient without interfaces, although it is not differentiable, because samples of $\mathcal G_\tau$ are
continuous but not differentiable. The factor $\tau^2$ matters only for regime V, since the two-phase regimes depend only on
the sign of the field. \Cref{fig:regimes} shows one sample of each regime together with its reference solution. The solution
is smooth inside each material and has kinks along the interfaces. At high contrast (regime IV) it is nearly flat in the
high-permeability material and concentrated in the low-permeability one.

\begin{table}[!htbp]
\centering
\caption{The five coefficient regimes of test problem 2. $\mathbf 1_{\{g>0\}}$ is the indicator of the set where
$g>0$, $D_{\rm disc}$ is the union of the discs, and $\mathcal G_\tau=\mathcal N(0,\tau^2(-\Delta+\tau^2I)^{-2})$.}
\label{tab:regimes}
\small
\begin{tabularx}{\linewidth}{@{}l>{\raggedright\arraybackslash}p{4.2cm}>{\raggedright\arraybackslash}X@{}}
\toprule
regime & coefficient $a(x)$ & description\\
\midrule
I & $3+9\,\mathbf 1_{\{g>0\}}$, $g\sim\mathcal G_3$ & Two materials separated by a random interface. Same
law as the benchmark of \cref{sec:darcy}, with new samples.\\[2pt]
II & $3+9\,\mathbf 1_{\{g>0\}}$, $g\sim\mathcal G_{10}$ & Same two materials, but the interface varies on a much
shorter length scale, comparable to the size of the local neighbourhood.\\[2pt]
III & $1+9\,\mathbf 1_{D_{\rm disc}}$ & A uniform background with $6$ to $14$ round inclusions of radius $0.03$ to $0.08$ at random positions; the
interfaces are closed curves.\\[2pt]
IV & $1+99\,\mathbf 1_{\{g>0\}}$, $g\sim\mathcal G_3$ & The same interfaces as regime I (same samples of $g$), but a
much stronger jump of $a$ across them.\\[2pt]
V & $\exp(g)$, $g\sim\mathcal G_3$ & A continuous coefficient without interfaces; the gradient of the solution has no jumps.\\
\bottomrule
\end{tabularx}
\end{table}

For each regime we generated $1100$ samples with the solver of \cref{sec:darcy} on a $421\times421$ grid and subsampled
them to $s=85$. The first $1000$ are used for training and the last $100$ for testing. The models and the training are as in
\cref{sec:darcy}, and we compare FNO, 2L-FNO and 2L-GKFNO with two seeds each.

\begin{figure}[!htbp]
\centering
\includegraphics[width=0.82\linewidth]{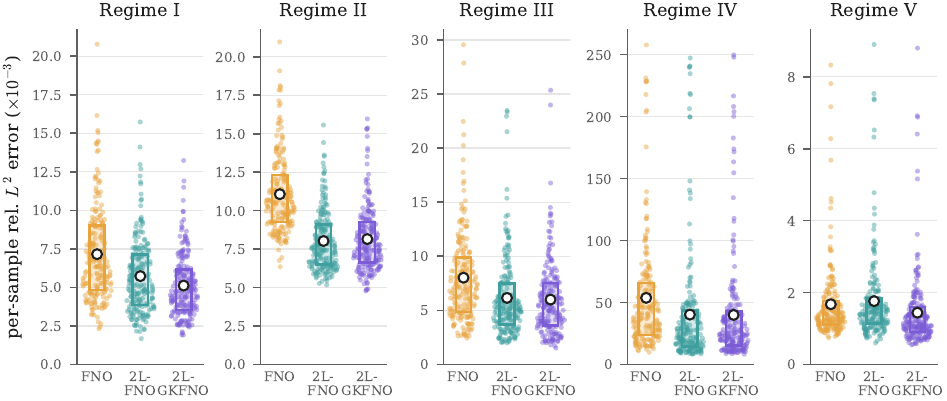}
\caption{Darcy flow in the five coefficient regimes of \cref{tab:regimes}: relative $L^2$ error of every test sample
(both seeds pooled, $200$ dots per model and regime). One panel per regime, each with its own linear axis, since the
error level differs strongly between regimes. The box spans the middle half of the samples and the open circle is the
mean, the value reported in \cref{tab:family}.}
\label{fig:family_dots}
\end{figure}

\Cref{tab:family} gives the mean test errors, \cref{tab:seeds} the error of each seed, and \cref{fig:family_dots} the error
of every test sample. The size of the error depends strongly on the regime, from about $10^{-3}$ in regime V to several
$10^{-2}$ in regime IV. In all five regimes and for both seeds, 2L-GKFNO is more accurate than the FNO, by $14$--$29\%$ on
average. Its advantage over 2L-FNO is largest in regimes I ($10.7\%$) and V ($18.3\%$), where it holds for both seeds. It is
small in regimes III ($2.5\%$) and IV ($0.7\%$). In regime II, 2L-FNO is $1.6\%$ more accurate on average, and each model is
better for one seed. The differences in regimes II--IV are thus within the variation between seeds.

\begin{table}[!htbp]
\centering
\caption{Darcy flow at $s=85$ in the five coefficient regimes of \cref{tab:regimes}: relative $L^2$ test error, mean of two seeds; in brackets
the change relative to the FNO. Last column: change of 2L-GKFNO relative to 2L-FNO.}
\label{tab:family}
\small
\resizebox{\ifdim\width>\linewidth\linewidth\else\width\fi}{!}{%
\begin{tabular}{@{}lcccr@{}}
\toprule
regime & FNO & 2L-FNO & \textbf{2L-GKFNO} & vs 2L-FNO\\
\midrule
I & $7.16\times10^{-3}$ & $5.73\times10^{-3}$ ($-19.9\%$) & $\mathbf{5.12\times10^{-3}}$ ($\mathbf{-28.5\%}$) & $\mathbf{-10.7\%}$\\
II & $1.107\times10^{-2}$ & $\mathbf{8.02\times10^{-3}}$ ($\mathbf{-27.5\%}$) & $8.15\times10^{-3}$ ($-26.4\%$) & $+1.6\%$\\
III & $8.02\times10^{-3}$ & $6.15\times10^{-3}$ ($-23.3\%$) & $\mathbf{6.00\times10^{-3}}$ ($\mathbf{-25.2\%}$) & $-2.5\%$\\
IV & $5.37\times10^{-2}$ & $4.02\times10^{-2}$ ($-25.1\%$) & $\mathbf{3.99\times10^{-2}}$ ($\mathbf{-25.6\%}$) & $-0.7\%$\\
V & $1.67\times10^{-3}$ & $1.76\times10^{-3}$ ($+5.1\%$) & $\mathbf{1.44\times10^{-3}}$ ($\mathbf{-14.1\%}$) & $\mathbf{-18.3\%}$\\
\bottomrule
\end{tabular}}
\end{table}

\begin{table}[!htbp]
\centering
\caption{Darcy flow at $s=85$ in the five coefficient regimes: relative $L^2$ test error of seed 0 / seed 1, and training
error after the last epoch, mean of the two seeds (all $\times10^{-3}$).}
\label{tab:seeds}
\small
\resizebox{\ifdim\width>\linewidth\linewidth\else\width\fi}{!}{%
\begin{tabular}{@{}lcccccc@{}}
\toprule
 & \multicolumn{3}{c}{test error, seed 0 / seed 1} & \multicolumn{3}{c@{}}{training error, mean}\\
\cmidrule(lr){2-4}\cmidrule(l){5-7}
regime & FNO & 2L-FNO & 2L-GKFNO & FNO & 2L-FNO & 2L-GKFNO\\
\midrule
I & $7.12$ / $7.19$ & $5.61$ / $5.85$ & $5.19$ / $5.05$ & $3.41$ & $2.35$ & $2.20$\\
II & $11.17$ / $10.97$ & $7.73$ / $8.32$ & $8.15$ / $8.15$ & $5.00$ & $3.32$ & $3.17$\\
III & $8.13$ / $7.90$ & $5.85$ / $6.45$ & $5.92$ / $6.08$ & $2.31$ & $1.77$ & $1.59$\\
IV & $54.75$ / $52.70$ & $41.38$ / $39.11$ & $41.21$ / $38.68$ & $8.65$ & $6.71$ & $6.00$\\
V & $1.65$ / $1.70$ & $1.71$ / $1.81$ & $1.43$ / $1.45$ & $0.91$ & $0.70$ & $0.67$\\
\bottomrule
\end{tabular}}
\end{table}

\begin{figure}[!htbp]
\centering
\includegraphics[width=0.74\linewidth]{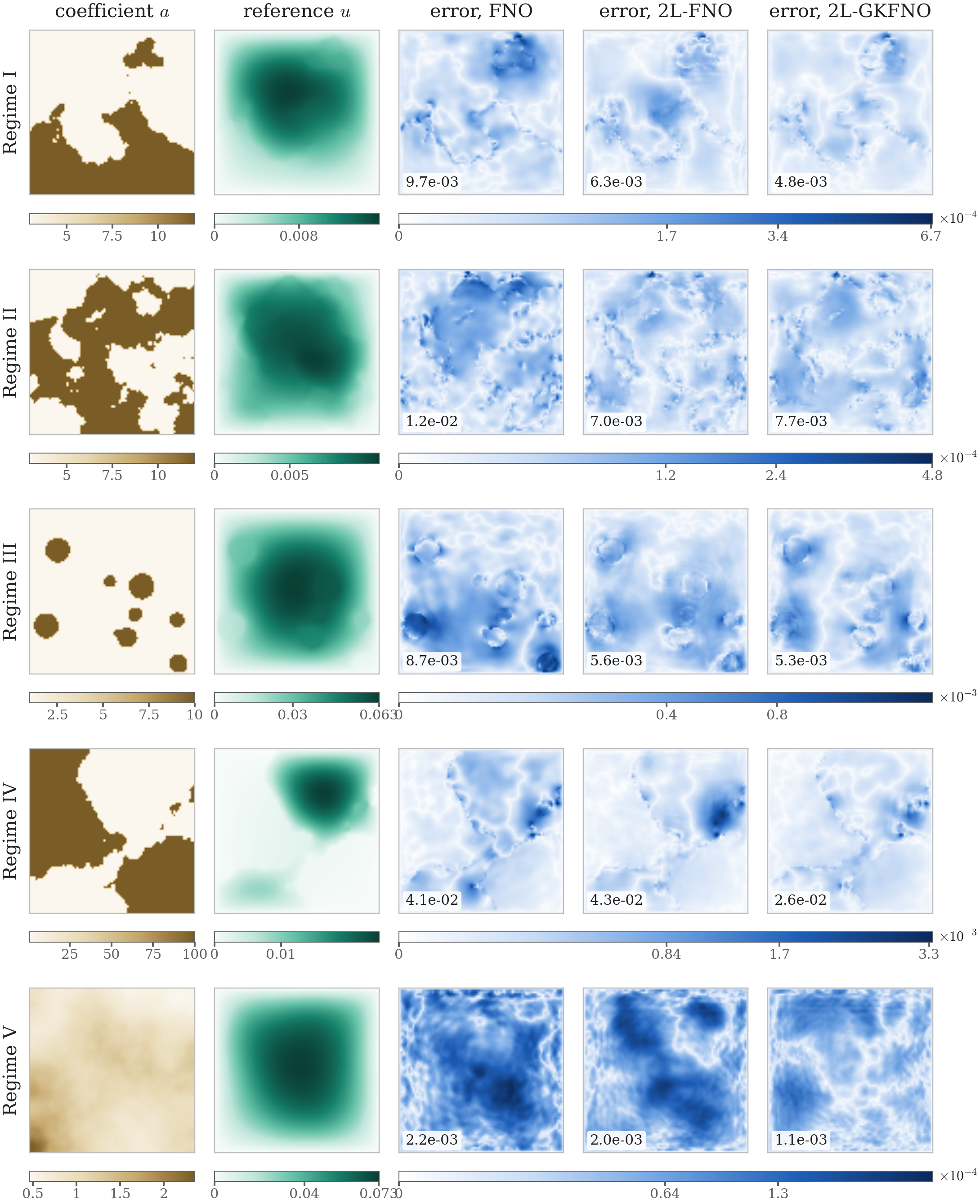}
\caption{Darcy flow in the five coefficient regimes ($s=85$, seed 0). Rows: regimes I--V of \cref{tab:regimes}. Columns: coefficient, reference
solution, and absolute error $|u-\hat u|$ of FNO, 2L-FNO and 2L-GKFNO. All colour bars are below the panels; in each row
the three error panels share one colour bar (square-root scale). Each row shows the test sample with the median
2L-GKFNO error; the box gives the relative $L^2$ error of the sample.}
\label{fig:family_fields}
\end{figure}

\Cref{fig:family_fields} shows, for each regime, the test sample with the median 2L-GKFNO error. In the four regimes
with interfaces (I--IV), the FNO error is again largest near the interfaces. In regime V, the error of all models is spread
over the domain, and the mean relative errors in \cref{tab:family} are about three to thirty times smaller than in the
other regimes.

In regime V, a fixed local convolution does not help: for both seeds, 2L-FNO is less accurate than the FNO, by $5\%$ on
average. It fits the training data better than the FNO ($0.70\times10^{-3}$ against $0.91\times10^{-3}$, \cref{tab:seeds})
but generalises less well. When the error is split by wavenumber as in \cref{sec:darcy}, 2L-FNO is $33\%$ more accurate than
the FNO above $|k|=12$ but $8\%$ less accurate below, where most of the error lies. 2L-GKFNO reaches a similar training
error ($0.67\times10^{-3}$), but its test error is $18\%$ below that of 2L-FNO and $14\%$ below that of the FNO. Its weights
let the local correction vary with the solution, while a fixed stencil applies the same correction at every point. This may
explain the difference, but we did not examine how the weights are distributed in space.

When the interfaces vary on a scale close to the size of the neighbourhood (regime II) or the contrast is high (regime IV),
the errors of 2L-FNO and 2L-GKFNO are within $2\%$ of each other, so a fixed stencil already captures most of what the local
level can do. The benefit of solution dependence is therefore largest for the continuous coefficient and negligible in
regimes II and IV. It does not increase with the contrast: regimes I and IV have the same interfaces, but the benefit is
$10.7\%$ in regime I and $0.7\%$ in regime IV.

\subsection{Test problem 3: Navier--Stokes equations}\label{sec:ns}

We consider the two-dimensional incompressible Navier--Stokes equations in vorticity form on the unit torus,
\begin{equation}\label{eq:ns}
  \partial_t\omega+\mathbf u\cdot\nabla\omega=\nu\Delta\omega+f,\qquad \nabla\cdot\mathbf u=0,\qquad
  \omega(\cdot,0)=\omega_0,
\end{equation}
where $\omega$ is the vorticity, $\mathbf u$ the velocity, $\nu$ the viscosity and $f$ a fixed forcing, as in the
benchmark of~\citet{li2021fno}. With $x=(x_1,x_2)$, the forcing is
$f(x)=0.1\big(\sin(2\pi(x_1+x_2))+\cos(2\pi(x_1+x_2))\big)$, and the initial vorticity $\omega_0$ is a sample of the
Gaussian random field $\mathcal N\big(0,7^{3/2}(-\Delta+49I)^{-5/2}\big)$ with periodic boundary conditions. The
reference solutions were computed by \citet{li2021fno} with a pseudospectral method on a $256\times256$ grid and
subsampled to $64\times64$. We learn the map from the vorticity at the first ten times, $t=1,\dots,10$, to the
vorticity at the next forty, $t=11,\dots,50$. At the viscosity used here, $\nu=10^{-3}$, the solution is smooth and
periodic, unlike in the Darcy problems. This problem therefore tests the model on a time-dependent nonlinear equation, and
multiscale accuracy is tested on the Darcy problems.

We use $1000$ training and $200$ test trajectories on the $64\times64$ grid and the space--time variant of the FNO
(FNO-3D), which treats time as a third dimension and predicts all forty times in one step. The local level of 2L-FNO and
2L-GKFNO is a $3\times3\times3$ neighbourhood in space and time, periodic in space (\cref{tab:hyper}). 2L-SKFNO was not
trained on this problem.

\begin{figure}[!htbp]
\centering
\includegraphics[width=0.82\linewidth]{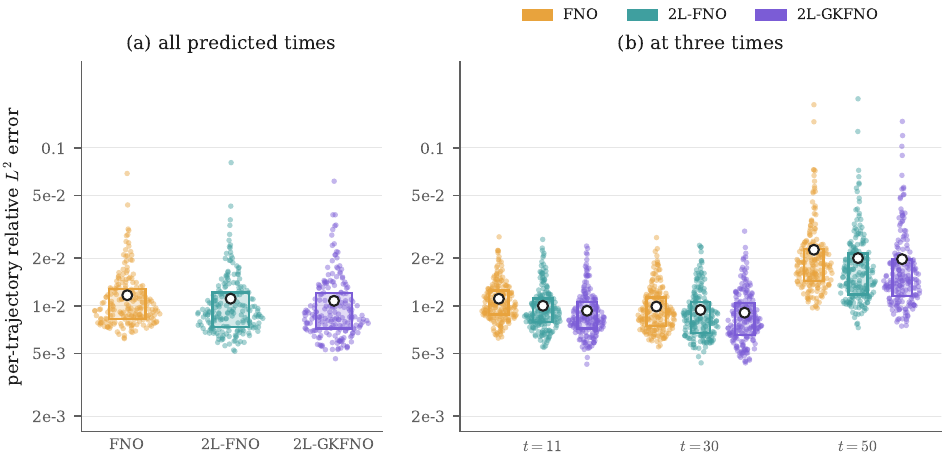}
\caption{Navier--Stokes, $\nu=10^{-3}$, seed 0: relative $L^2$ error of every test trajectory ($200$ dots per model;
logarithmic axis), drawn as in \cref{fig:darcy_errors}. (a) Error over all forty predicted times; the open circle is the
mean reported in \cref{tab:ns}. (b) Error at $t=11$, $30$ and $50$; in each group, from left to right, FNO, 2L-FNO and 2L-GKFNO.}
\label{fig:ns_box}
\end{figure}

2L-GKFNO lowers the error of the FNO by $7.8\%$ and that of 2L-FNO by $3.1\%$ (\cref{tab:ns}). It is more accurate than the
FNO on $76\%$ and than 2L-FNO on $61\%$ of the $200$ test trajectories. \Cref{fig:ns_box} shows the error of every
trajectory. At each of the three times shown there, 2L-GKFNO has the lowest mean error of the three models. Only one seed
was used, so the size of these gains, in particular the $3\%$ over 2L-FNO, should be confirmed with more runs.

\begin{table}[!htbp]
\centering
\caption{Navier--Stokes, $\nu=10^{-3}$, $64\times64$, seed 0: relative $L^2$ test error over all forty predicted
times.}
\label{tab:ns}
\small
\begin{tabular}{@{}lrcc@{}}
\toprule
model & params & rel.\ $L^2$ error & vs FNO\\
\midrule
FNO & 6.56M & $1.167\times10^{-2}$ & --\\
2L-FNO & 6.60M & $1.110\times10^{-2}$ & $-4.9\%$\\
\textbf{2L-GKFNO} & 6.65M & $\mathbf{1.076\times10^{-2}}$ & $\mathbf{-7.8\%}$\\
\bottomrule
\end{tabular}
\end{table}

Our FNO error ($1.17\times10^{-2}$) is higher than the $0.86\times10^{-2}$ reported in~\citet{li2021fno} for this setting,
although the architecture has the published size and the recipe is that of the released code. The difference may come from
the hardware and software (Apple GPU, recent PyTorch) or from the data split, since we take the first $1000$ and the last
$200$ trajectories of the public file, but we have not identified the cause. The three models in \cref{tab:ns} share code,
data and hardware, so they can be compared with each other, but not with published values.

\begin{figure}[!htbp]
\centering
\includegraphics[width=0.82\linewidth]{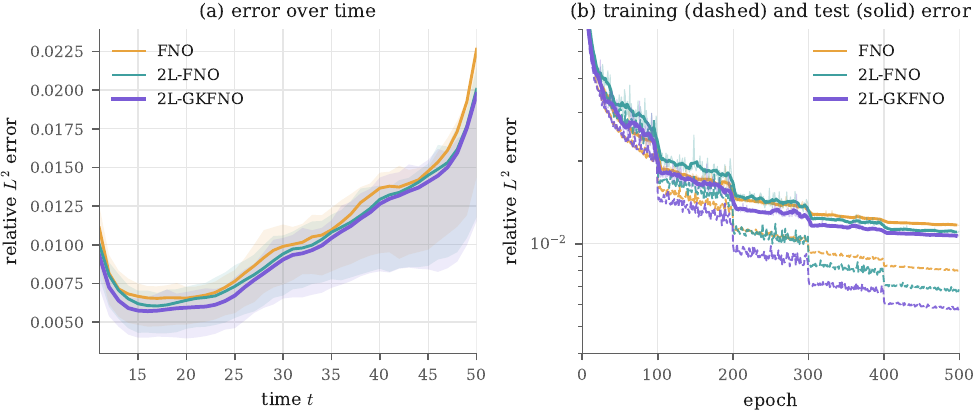}
\caption{Navier--Stokes, $\nu=10^{-3}$, seed 0. (a) Relative $L^2$ error against time: mean over the $200$ test
trajectories (line) and the range of the middle half of the trajectories (band; shown for FNO and 2L-GKFNO). (b) Error
during training, as in \cref{fig:darcy_training}(a).}
\label{fig:ns_analysis}
\end{figure}

The error of all models first decreases, is smallest between about $t=15$ and $t=22$, and then grows until the end of the
time window (\cref{fig:ns_analysis}(a)). 2L-GKFNO is the most accurate model at all forty times. Its error is
$0.93\times10^{-2}$ against $1.11\times10^{-2}$ for the FNO at $t=11$, and $1.97\times10^{-2}$ against $2.26\times10^{-2}$ at
$t=50$. During training (\cref{fig:ns_analysis}(b)), the test errors of 2L-GKFNO and the FNO are close until the first
learning-rate decay at epoch $100$, and that of 2L-GKFNO is lower afterwards. The test error of 2L-FNO falls below that of
the FNO only after the decay at epoch $300$. Unlike for Darcy flow, the gap between training and test error at the end of
training is larger for 2L-GKFNO than for the FNO.

\begin{figure}[!htbp]
\centering
\includegraphics[width=0.78\linewidth]{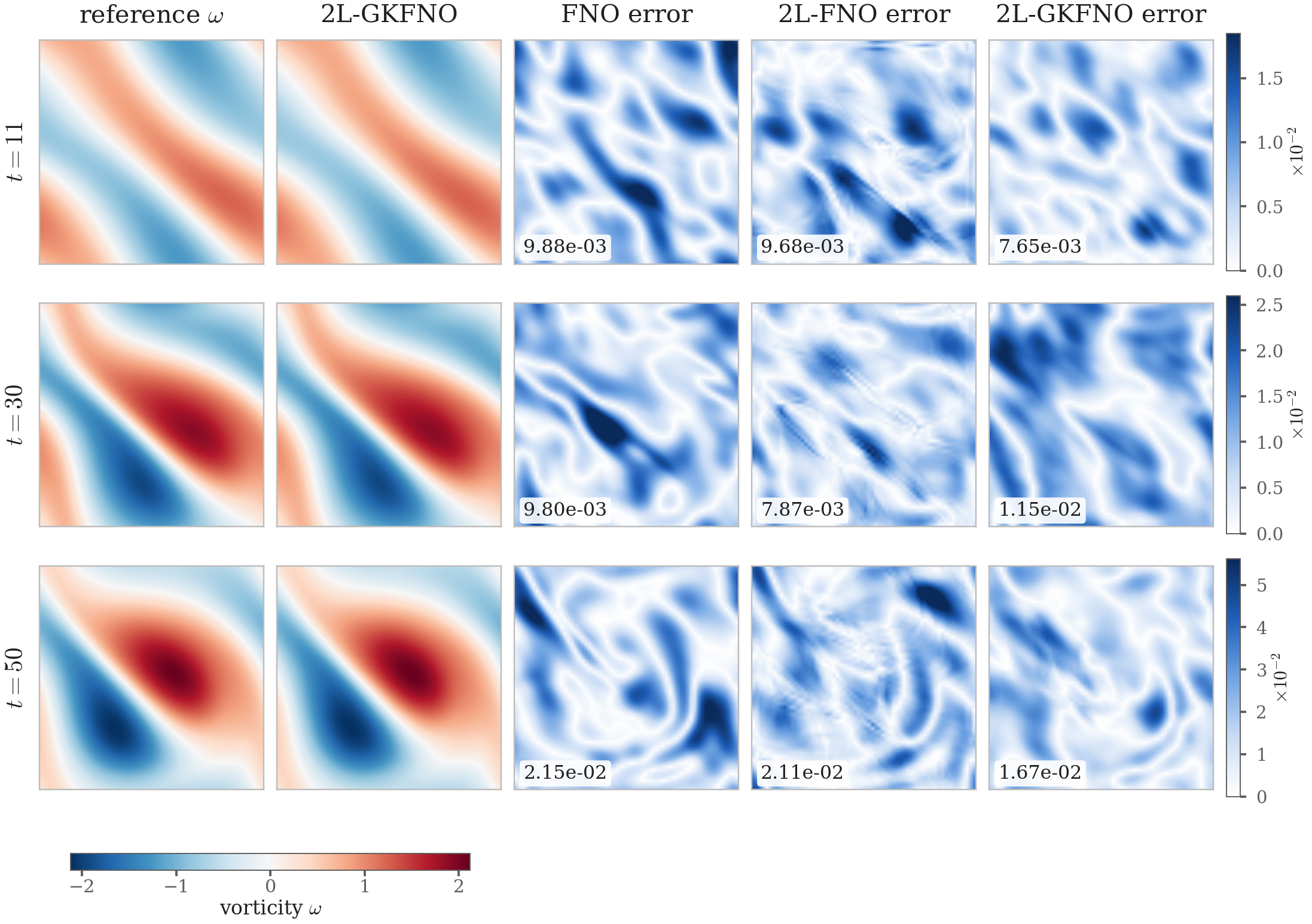}
\caption{Navier--Stokes, $\nu=10^{-3}$: the test trajectory with the median error ratio 2L-GKFNO/FNO. Rows: $t=11$,
$30$ and $50$. Columns: reference vorticity, 2L-GKFNO prediction, and absolute error of FNO, 2L-FNO and 2L-GKFNO. The
two vorticity columns share the colour bar at the bottom; the three error panels of each row share the colour bar on
the right (linear scale). The box gives the relative $L^2$ error of each prediction at that time.}
\label{fig:ns_fields}
\end{figure}

\Cref{fig:ns_fields} shows the test trajectory whose error ratio 2L-GKFNO/FNO is the median over the test set. The
prediction of 2L-GKFNO looks the same as the reference at the resolution of the figure. Its error is smaller than that of the
FNO at $t=11$ and $t=50$ but larger at $t=30$. Over the whole trajectory it is $1.00\times10^{-2}$, against
$1.14\times10^{-2}$ for the FNO. The error of 2L-FNO shows thin, grid-scale streaks that the other two models do not have.

The gain on this problem is smaller than on Darcy flow, probably because the solution is smooth and periodic. The Fourier
block already represents most of it, and less is left for the local level to correct.

\subsection{Computational cost}\label{sec:cost}

\Cref{tab:cost} lists the time of a training step on Darcy flow. The fine level of 2L-GKFNO approximately doubles the time
of the FNO and adds $20\%$ to that of 2L-FNO. A graph kernel that evaluates a small network on every edge, as in a graph
neural operator, was about $17$ times slower than \cref{alg:layer}.

\begin{table}[!htbp]
\centering
\caption{Training cost on Darcy flow at $s=85$: time of a forward and backward pass for a batch of $20$ on one Apple M4 Max GPU (PyTorch, MPS).
The graph kernel with a network per edge was timed only as a reference for the cost; it was not trained.}
\label{tab:cost}
\small
\begin{tabular}{@{}lr@{}}
\toprule
model & time per step (ms)\\
\midrule
FNO & 186\\
2L-FNO & 300\\
2L-GKFNO & 361\\
graph kernel with a network per edge & 6300\\
\bottomrule
\end{tabular}
\end{table}

In space--time the convolutions are relatively more costly on the hardware used, about $230$\,ms per stencil and layer
against $70$\,ms for the Fourier block. An epoch on the Navier--Stokes problem, including the evaluation on the test set,
takes $121$\,s for the FNO, $208$\,s for 2L-FNO and $457$\,s for 2L-GKFNO. The error reduction of $7.8\%$ on this problem thus
requires $3.8$ times the training time of the FNO, and we did not compare with an FNO of equal training time. From the
isolated timings, two stencils in each of four layers would add only about $185$\,s to the training steps of an epoch, while
the measured difference to the FNO is $336$\,s. The measured time was stable over all $500$ epochs, and we did not identify
the source of the additional time.

\FloatBarrier
\section{Conclusion}\label{sec:concl}

We proposed 2L-GKFNO, a neural operator whose layers combine the global Fourier kernel of the FNO with a local graph
kernel whose edge weights depend on the current solution at both ends of each edge. The local kernel is a
product--convolution operator, computed exactly by a few convolutions at linear cost, and the model contains the FNO
and the two-level FNO with a fixed local convolution (2L-FNO) as special cases.

On the Darcy problems with interfaces, a fixed local level reduces the error of the FNO by $14$--$28\%$. On a continuous
coefficient without interfaces, it increases the error by $5\%$. 2L-GKFNO is more accurate than the FNO in every case. Its
error is below that of 2L-FNO by $7$--$12\%$ on the Darcy benchmark, by $18\%$ for the continuous coefficient and by $3\%$ on
Navier--Stokes. On the Darcy benchmark at $s=85$, the only case in which it was trained, the static-kernel model 2L-SKFNO
reproduces only a small part of this gain, so most of the gain there comes from the solution-dependent weights.

The gain over 2L-FNO depends on the coefficient. It is small or absent for round inclusions, at very high contrast and for
interfaces at the scale of the neighbourhood (regimes II--IV), where the differences are within the variation between seeds.
In regimes I and V and on the benchmark at all three resolutions, the gain holds for both seeds. Our results use two seeds
(one for Navier--Stokes) and no validation split. We compared 2L-GKFNO only with the FNO and its two-level variants, and not
with LocalNO, LOGLO-FNO, U-FNO or attention-based operators such as HANO. We also did not study how sensitive it is to $r$ and
$Q$, or how much the receiver and the sender weights contribute separately. In space--time the local convolutions dominate
the cost on the hardware used.

The stencils are defined in grid cells, so the model is tied to the training resolution. Parameterising them by physical
offsets with a fixed physical radius, as in~\citet{liu2024local}, would allow zero-shot super-resolution and irregular
meshes, where the convolutions become sparse matrix products. The fine level acts on the full hidden state, so the two levels
overlap in frequency content. Applying it only to the modes that the Fourier block does not keep would give a strict
two-level split.

In future work, we will compare 2L-GKFNO with other local and adaptive operators and test it on harder problems, such as
flows at higher Reynolds number. The radius and the number of terms could also be chosen adaptively, per layer or per region,
and the two levels could be extended to a hierarchy of local kernels with growing radii on successively coarsened grids, at a
cost that stays linear in the number of grid points. An approximation theory that relates the number of product--convolution
terms to the error is still missing. For a piecewise-constant coefficient with $P$ phases, the edge weight of the
finite-volume scheme needs at most $P$ terms, independently of the resolution (\cref{sec:motivation}), but it is open
whether a similar bound holds for the trained layers. The structure of the equation could also be built into the edge
weights. For example, weights that are symmetric under exchange of the two end points and sum to zero over each neighbourhood
give a local operator in flux form, whose output sums to zero over the grid, as that of a discrete divergence does.

\section*{Declaration of competing interest}
The authors declare that they have no known competing financial interests or personal relationships that could
have appeared to influence the work reported in this paper.

\section*{Acknowledgements}
Y.Z.\ is grateful to acknowledge the support of the National Natural Science Foundation of China (NSFC) under the Grant
No.~12401562.

\section*{Data availability statement}
The data used in this work consist of input--solution pairs for the three test problems. The Darcy benchmark data
and the Navier--Stokes data are the publicly available data sets of~\citet{li2021fno}, available at
\url{https://drive.google.com/drive/folders/1UnbQh2WWc6knEHbLn-ZaXrKUZhp7pjt-}. The data sets of the five
coefficient regimes (\cref{tab:regimes}) were generated by the authors with the finite-difference solver described in
\cref{sec:family}; they are not included in the manuscript, but the script that generates them, with the random seed used here, is
part of the code repository, so that they can be reproduced. The code that defines the models and reproduces
the experiments is available at \url{https://github.com/chhmou/tlgkfno}.

\section*{Declaration of generative AI in the writing process}
During the preparation of this work the authors used Claude Opus 5.5, Claude Opus 5.6 and Claude Fable 5.2 (Anthropic) in order to
assist with drafting and revising the text and to improve its readability and language. After using these tools, the authors reviewed and edited the
content as needed and take full responsibility for the content of the publication. The same tools assisted with writing the
code and the scripts for analysis and figures.

\bibliographystyle{plainnat}
\bibliography{ref_arxiv}

\end{document}